\documentclass{article}

\PassOptionsToPackage{numbers, compress}{natbib}

\usepackage[main, final]{neurips_2026}

\usepackage[utf8]{inputenc} 
\usepackage[T1]{fontenc}    
\usepackage{hyperref} 
\usepackage{url}            
\usepackage{booktabs}       
\usepackage{amsfonts}       
\usepackage{nicefrac}       
\usepackage{microtype}      
\usepackage{xcolor}         
\usepackage{amsmath,amssymb,amsthm,mathtools}
\usepackage{algorithm,algpseudocode}
\usepackage{float}

\usepackage{float} 
\usepackage{abbreviations}

\usepackage{xspace}
\usepackage[scaled=0.90]{helvet}

\newcommand{\Reg}{\operatorname{Reg}}

\newcommand{\algname}[1]{\textsf{#1}}
\newcommand{\EQOL}{\algname{EQOL}\xspace}
\newcommand{\LinUCB}{\algname{LinUCB}\xspace}
\newcommand{\LinTS}{\algname{LinTS}\xspace}
\newcommand{\OFUL}{\algname{OFUL}\xspace}
\newcommand{\UCB}{\algname{UCB}\xspace}
\newcommand{\UCBL}{\algname{UCB-L}\xspace}
\newcommand{\QGLOC}{\algname{QGLOC}\xspace}
\newcommand{\LinPHE}{\algname{LinPHE}\xspace}

\title{Linear Contextual Bandits with Quasi-Optimism}

\author{%
  Min-hwan Oh \\
  Seoul National University\\
  \texttt{minoh@snu.ac.kr}\\
  \And
  Harin Lee\\
  University of Washington\\
  \texttt{leeharin@cs.washington.edu}\\
}

\begin{document}

\maketitle

\begin{abstract}
Many linear contextual bandit algorithms are built around pointwise optimism: their exploration bonuses are calibrated so that the resulting indices simultaneously upper-bound the expected rewards of all available
actions with high probability.
We study an alternative principle of \emph{quasi-optimism}, in which the index is allowed to be smaller than a valid confidence bound. 
We propose and analyze \EQOL, an algorithmic framework that replaces the usual confidence-radius bonus with the capped quadratic bonus $\min \{c_{1,t}\norm{x}_{V_t^{-1}}^2,\, c_{2,t}\norm{x}_{V_t^{-1}}\}$.
Its quadratic branch can be pointwise smaller than the \UCB bonus,
so the resulting index need not be optimistic.
We prove a general regret bound for arbitrary coefficients
$(c_{1,t},c_{2,t})$, separating the exploration cost from the quasi-optimistic residual.
With a single gap-agnostic coefficient schedule, \EQOL recovers the high-probability minimax $\widetilde{\mathcal{O}}(d\sqrt T)$ regret bound and a uniform gap-dependent
$\widetilde{\mathcal{O}}(d^2/\Delta_{\min,T})$ bound, which are optimal up to logarithmic factors.
We also provide a geometric interpretation of \EQOL through action-dependent ellipsoids, clarifying how quasi-optimism differs from simply shrinking a \UCB bonus.
Experiments show that \EQOL consistently outperforms the evaluated baselines.
\end{abstract}

\section{Introduction}

Linear contextual bandits
~\citep{abe1999associative,auer2002using,dani2008stochastic}
are a foundational model for feature-based sequential decision making.
Classical algorithms such as \LinUCB and \OFUL
~\citep{li2010contextual,chu2011contextual,abbasi2011improved}
use exploration bonuses that scale linearly with the self-normalized
norm of the feature vector.
This linear dependence matches the uncertainty scale in
prediction-error bounds, and the bonuses are calibrated so that
the resulting indices simultaneously upper-bound the true expected
rewards of all available actions with high probability.
Such linear bonuses support minimax-optimal regret guarantees
up to logarithmic factors
~\citep{dani2008stochastic,abbasi2011improved}.
The same scale of uncertainty also serves as a reference in
frequentist analyses of randomized exploration methods, including
Thompson sampling and ensemble sampling, for calibrating and
controlling randomization~\citep{agrawal2013thompson,abeille2017linear,kveton2020perturbed,kveton2020randomized,janz2024ensemble,lee2024improved}.
Linear scaling with the self-normalized norm has therefore served as
a standard and central principle for the design and analysis of exploration
in linear contextual bandit algorithms.

Quadratic bonuses, however, remain relatively understudied compared
to the widely used linear bonuses.
They are not without theoretical support: they have been shown to
admit regret guarantees in linear contextual bandits and their
extensions~\citep{jun2017scalable,xu2020upper,hung2021reward,simchi2023regret}.
Yet it remains open whether quadratic exploration can achieve
near-optimal regret in both the worst-case and gap-dependent regimes
simultaneously under a single gap-agnostic coefficient schedule.
This challenge is not only theoretical but also practical.
Practical understanding of how to calibrate quadratic exploration
remains incomplete, particularly when pointwise optimism is not
guaranteed.
For fixed coefficients, a quadratic bonus decays more rapidly than
a linear bonus as the self-normalized norm decreases, potentially
reducing exploration in well-observed directions.
However, a rapidly shrinking bonus may lead to
underestimation and result in poorer empirical performance.
Hence, a key question is how to calibrate quadratic exploration
to balance these effects and deliver empirical performance gains
over commonly used linear bonuses.
These motivate the central research questions:
\begin{itemize}
    \item Can a linear contextual bandit algorithm based on
    a quadratic exploration bonus achieve both worst-case and
    gap-dependent regret guarantees that are minimax optimal
    up to logarithmic factors, with a single gap-agnostic schedule
    and without requiring pointwise~optimism?

    \item Can exploration based on quadratic bonuses also deliver practical performance gains over established linear bandit algorithms without empirical coefficient tuning?
\end{itemize}

In this work, we address these questions through the principle of
\emph{quasi-optimism}~\citep{lee2025minimax,lee2026unified}.
We propose and analyze \EQOL~(Algorithm~\ref{alg:EQOL}), which uses a capped quadratic
bonus.
Our general regret bound applies to arbitrary deterministic
coefficient schedules and separates the exploration cost from
the residual prediction error left uncovered by the bonus.
A single gap-agnostic schedule yields both the standard
high-probability minimax guarantee and a uniform
gap-dependent guarantee.
We complement these upper bounds with a lower bound for arbitrary
algorithms, establishing minimax optimality up to logarithmic
factors both without a gap constraint and over classes of
instances with a prescribed positive contextual gap.
Experiments on contextual bandit benchmarks demonstrate substantial
regret reductions relative to standard baselines.
We summarize our contributions as~follows.

\begin{itemize}
    \item \textbf{A capped quadratic exploration bonus.}
    We study \EQOL{}, an algorithmic framework that extends schedule-based quasi-optimism from multi-armed bandits (and tabular reinforcement learning)~\citep{lee2025minimax,lee2026unified} to linear contextual bandits.
    This framework replaces the standard \UCB bonus
    with the capped quadratic bonus
    \vspace{-0.1cm}
    \[
    \min\left\{c_{1,t}\norm{x}_{V_t^{-1}}^2,\,
    c_{2,t}\norm{x}_{V_t^{-1}}\right\},
    \vspace{-0.1cm}
    \]     
    for arbitrary coefficients \((c_{1,t},c_{2,t})\).
    This bonus is generally not a valid confidence radius and can be pointwise
    smaller than the \UCB bonus.
    Thus, \EQOL need not be pointwise optimistic, while retaining essentially the same computational structure as \LinUCB{}.

    \item \textbf{General quasi-optimism analysis.}
    We provide a general regret analysis for the capped index that does not rely on exact optimism.
    An error-control inequality quantifies the prediction-error residual associated with the quadratic branch and the linear cap in self-normalized geometry.  
    This yields a general regret bound for arbitrary
    deterministic coefficients \((c_{1,t},c_{2,t})\), separating the exploration
    cost from the quasi-optimistic residual term~(\pref{thm:EQOL-max-master}).

    \item \textbf{Near-optimal gap-independent and gap-dependent regret.}
    Although the \EQOL index need not be pointwise optimistic, 
    we prove that a single gap-agnostic schedule simultaneously achieves the standard high-probability
    minimax regret bound $\widetilde{\mathcal{O}}(d\sqrt T)$ and the uniform gap-dependent bound $\widetilde{\mathcal{O}}(d^2/\Delta_{\min,T})$.
    These guarantees hold for the same capped index and the same coefficient schedule.
    We complement them with a lower bound of
    \(\Omega(\min\{T,d\sqrt T,d^2/\Delta\})\), establishing minimax
    optimality up to logarithmic factors~(\pref{thm:EQOL-gap-lower}).  
    Within the \EQOL{} framework, 
    we further show that uncapped quadratic bonuses with growing coefficients can cause persistent over-exploration 
    even on noiseless instances with a fixed positive gap.
    This clarifies the role of the linear cap in achieving gap-dependent regret bounds~(\pref{thm:EQOL-cap-necessity}).

    \item \textbf{Geometric interpretation via action-dependent ellipsoids.}
    \LinUCB can be interpreted as optimizing over a single confidence
    ellipsoid fixed over actions.  
    In contrast, \EQOL evaluates each action through an
    action-dependent ellipsoid whose radius depends on
    \(\norm{x}_{V_t^{-1}}\).  This geometric view explains how \EQOL differs fundamentally from
    the standard \UCB algorithm and why quasi-optimism is more than simply
    shrinking the exploration coefficient.

    \item \textbf{Empirical validation.}
    We evaluate \EQOL against canonical linear contextual bandit baseline methods. 
    Across synthetic experiments and  bandit benchmarks constructed from real-world data, \EQOL consistently and substantially outperforms the baseline methods.  
    These results suggest that quasi-optimistic exploration can be practically beneficial while retaining strong theoretical guarantees (see \pref{sec:experiment} and \pref{app:experiment}).
\end{itemize}

\section{Preliminaries}
\label{sec:preliminaries}

\vspace{-0.1cm}

\subsection{Notation}
\vspace{-0.1cm}

For real numbers
\(a,b\), write \(a\wedge b:=\min\{a,b\}\), \(a\vee b:=\max\{a,b\}\), and
\((a)_+:=a\vee0\).  
For a positive semidefinite matrix \(M\), write
\(\norm{x}_M:=\sqrt{x^\top Mx}\), and let \(I_d\) denote the \(d\times d\)
identity matrix.  All logarithms are natural.  We reserve \(\delta\in(0,1)\)
for failure probabilities.

\subsection{Related work}
\label{subsec:related-work}
\vspace{-0.1cm}

\paragraph{Inverse-count bonuses in multi-armed bandits.}
Multi-armed bandits are a special case of linear bandits with the
fixed, finite action set \(\Xcal_t=\{e_1,\ldots,e_d\} \subset \mathbb{R}^d \) for all \(t\),
where \(e_i\) is the \(i\)-th standard basis vector.
For each action \(x \in \Xcal_t\), let
\(N_t(x):=\sum_{s<t}\mathbf{1}\{x_s=x\}\)
denote its number of pulls before round \(t\).
Since \(V_t=\lambda I_d+\sum_{s < t}x_sx_s^\top\), the quadratic
bonus satisfies
\(c_{t}\norm{x}_{V_t^{-1}}^2
= c_{t}/(\lambda+N_t(x))\).
Thus, quadratic exploration reduces to inverse-count exploration
in the multi-armed bandit setting, with \(\lambda\) acting as an initial
pseudo-count.
In contrast to standard \UCB-type bonuses, which scale as
\(1/\sqrt{N_t(x)}\) up to logarithmic factors
\citep{auer2002finite,audibert2009minimax,auer2010ucb},
inverse-count bonuses depend on \(N_t(x)\) through \(c/N_t(x)\),
where the coefficient $c$ may depend on time or the horizon.
An early theoretical analysis of inverse-count exploration
appears in tabular reinforcement learning, which is a generalization of multi-armed bandits.
\citet{kolter2009near} use inverse posterior-count reward bonuses
and establish near-Bayes-optimal sample-complexity guarantees.
\citet{liu2020exploration} derive Gaussian reward-biased likelihood
indices with bonuses of the form \(c_{t}/N_t(x)\) and establish
logarithmic regret for suitable, gap-dependent choices of the bias,
along with an adaptive variant.
\citet{simchi2022simple,simchi2025simple} analyze horizon- and
time-dependent inverse-count bonuses to control both expected regret
and the probability of large regret.
\citet{simchi2023stochastic} further study capped bonuses of the form
\(\big(c_{1,t}/N_t(x)\big)
\wedge\big(c_{2,t}/\sqrt{N_t(x)}\big)\)
and characterize tradeoffs among worst-case regret,
instance-dependent regret, and tail risk.
\citet{chen2023little} analyze power-law bonuses
\((c_x\log t/N_t(x))^\tau\), with arm-dependent constants \(c_x>0\),
including inverse-count bonuses at \(\tau=1\), and establish
logarithmic-regret guarantees under noise- and gap-dependent conditions.
In tabular reinforcement learning, \citet{lee2025minimax} establish
minimax guarantees through quasi-optimism with inverse-count bonuses.
Building on this framework, \citet{lee2026unified} analyze arbitrary
coefficient schedules in capped inverse-count bonuses for both
multi-armed bandits and reinforcement learning, obtaining
gap-independent and gap-dependent distributional-regret guarantees
uniformly over confidence levels.
These works highlight the importance of coefficient schedules and
the control of underestimation in analyzing inverse-count exploration.
\vspace{-0.2cm}

\paragraph{Quadratic bonuses in linear and generalized-linear bandits.}

Linear contextual bandits have been extensively studied~\citep{abbasi2011improved,chu2011contextual,agrawal2013thompson,abeille2017linear,lu2017ensemble,kveton2020perturbed,hao2020adaptive,kirschner2021asymptotically,hanna2023contexts,janz2024ensemble,lee2024improved,
yi2026exploration}.
However, exploration bonuses that
are quadratic in the self-normalized uncertainty have received much less
attention.  
\citet{jun2017scalable} use a quadratic bonus to facilitate efficient
action selection in generalized-linear bandits and obtain
\(\widetilde{\mathcal{O}}(d^{5/4}\sqrt{T})\) regret,
with a suboptimal dependence on the dimension.
\citet{xu2020upper} establish regret guarantees using quadratic
bonuses in linear and generalized-linear models under i.i.d. contexts.
Their design matrices are constructed by evaluating past policies
in the current context.
Using the usual ridge-regression estimate and the observed-data Gram
matrix, \citet{hung2021reward} analyze a quadratic-bonus index that
coincides with the uncapped special case of \EQOL.
In our notation, their choice
\(c_{1,t}=\sqrt{t}/2\) and \(c_{2,t}=\infty\) yields
\(\mathcal{O}(d\sqrt{T}\log T)\) high-probability regret.
Closely related to our work,
\citet{simchi2023regret,simchi2025simple} study tradeoffs between
expected regret and tail risk, with extensions to linear bandits.
In particular, the anytime construction of their linear bandit extension~\citep{simchi2023regret}
uses 
the bonus
$[
\eta(t/d)^\alpha
\sqrt{d}\,\|x\|_{V_t^{-1}}^2
\,\wedge\,
\sqrt{f(t)}\,\|x\|_{V_t^{-1}}
]
+\sqrt{d}\,\|x\|_{V_t^{-1}},$
where \(\eta>0\), \(\alpha\in[1/2,1)\), and \(f\) is 
a positive nondecreasing function that satisfies \(f(t)=\omega(\log t)\).
The additive term ensures that this bonus retains a linear component
in the self-normalized norm even when the quadratic branch is active in the minimum of the first term.
This is a structural distinction from \EQOL,
whose bonus consists solely of the minimum of the quadratic and linear
branches, without an additional linear term.

\subsection{Linear contextual bandit}
\vspace{-0.1cm}

We consider the standard linear contextual bandit model with stochastic rewards.
Fix a dimension \(d\ge1\).  An unknown parameter \(\theta_*\in\RR^d\)
satisfies \(\norm{\theta_*}_2\le S\).  At each round \(t=1,2,\ldots\), 
the decision-making agent observes a nonempty compact action set \(\Xcal_t\subset\RR^d\), chooses
an action \(x_t\in\Xcal_t\), and then observes the reward $y_t=x_t^\top\theta_*+\eta_t$, where $\eta_t$ is a stochastic noise term.

The action sets may be random and history-dependent, but are nonanticipating.
Formally, with filtration
$\Fcal_t:=
\sigma(\Xcal_1,x_1,y_1,\ldots,\Xcal_t,x_t,y_t)$ and
$\Fcal_0:=\{\emptyset,\Omega\}$,
the action \(x_t\) is measurable with respect to the information available after
\(\Xcal_t\) is revealed and before \(y_t\) is observed.  We assume
\(\norm{x}_2\le L\) for all \(x\in\Xcal_t\) and all \(t\), and the noise is
conditionally \(R\)-sub-Gaussian. That is,
$\EE \big[\exp(s\eta_t)\, |\, \Fcal_{t-1},\Xcal_t,x_t\big]
    \le
    \exp\big(\frac{s^2R^2}{2}\big)$
    for $s\in\RR$.
This implies \(\EE[\eta_t\, | \,\Fcal_{t-1},\Xcal_t,x_t]=0\).  For each
round, let the optimal action be \(x_t^\star\in\argmax_{x\in\Xcal_t}x^\top\theta_*\), which exists
because \(\Xcal_t\) is compact and \(x\mapsto x^\top\theta_*\) is
continuous.  The pseudo-regret is defined as $    \Reg(T):=
\sum_{t=1}^T \left(x_t^{\star\top}\theta_*-x_t^\top\theta_*\right).$


\section{Algorithm: \EQOL{}
}

We present \EQOL{} (\textit{Exploration via Quasi-Optimism for Linear
Bandits}), summarized in Algorithm~\ref{alg:EQOL}.

\begin{algorithm}[H]
\caption{\EQOL: Exploration via Quasi-Optimism for Linear Bandits
}
\label{alg:EQOL}
\begin{algorithmic}[1]
\State \textbf{Input:} \(\lambda>0\), positive sequences \(\{c_{1,t}\}_{t\ge1}\) and \(\{c_{2,t}\}_{t\ge1}\)
\State Initialize \(V_1\gets \lambda I_d\), \(b_1\gets 0\), \(\widehat\theta_1\gets 0\)
\For{\(t=1,2,\dots,T\)}
    \State Compute
    $\displaystyle x_t\in\argmax_{x\in\Xcal_t}
    \left\{
    x^\top\widehat\theta_t
    +
    \left(c_{1,t}\norm{x}_{V_t^{-1}}^2\,
    \wedge\,
    c_{2,t}\norm{x}_{V_t^{-1}}\right)
    \right\}
    $
    \State Pull arm $x_t$, and observe reward \(y_t\)
    \State Update \(V_{t+1}\gets V_t+x_tx_t^\top\),\,
     \(b_{t+1}\gets b_t+x_ty_t\),\,
    and\, \(\widehat\theta_{t+1}\gets V_{t+1}^{-1}b_{t+1}\)
\EndFor
\end{algorithmic}
\end{algorithm}

\paragraph{Algorithmic form.}
The Algorithm~\ref{alg:EQOL} has a structure similar to \LinUCB{}.
The key difference lies in the exploration bonus used to score candidate actions.
For each \(x\in\Xcal_t\), \EQOL uses the index
\begin{equation*}\label{eq:EQOL-index}
x^\top\widehat\theta_t
+
\left(c_{1,t}\norm{x}_{V_t^{-1}}^2\,
\wedge\,
c_{2,t}\norm{x}_{V_t^{-1}}\right).    
\end{equation*}
The first branch of the bonus is quadratic in the self-normalized uncertainty,
while the second caps the bonus by a linear term.
The coefficient schedules $(c_{1,t},c_{2,t})$ are arbitrary
deterministic sequences with $c_{1,t}>0$ and $c_{2,t}>0$.
Since the bonus is the minimum of the two terms, choosing $c_{2,t}$ 
to be not larger than the exploration coefficient used by \LinUCB{}
ensures that the \EQOL{} bonus is not larger than the \LinUCB{}
bonus for any action.
The analysis in Section~\ref{sec:theory}
quantifies the prediction-error residual left uncovered by this bonus,
and the regret bounds characterize how the coefficient schedules
and the linear cap affect performance.

\paragraph{Computational cost.}
\EQOL has essentially the same computational cost as \LinUCB.  
For a
candidate action \(x\), \LinUCB already computes the quadratic form
$x^\top V_t^{-1}x$
before taking its square root to form a linear bonus.  \EQOL uses
the same quantity and only applies a scalar multiplication and a minimum over two terms.  
Thus, for a finite set of actions, evaluating the \EQOL index over all actions has the same order of computation as evaluating the usual \LinUCB index.  
For general compact action sets, the optimization oracle requirement is comparable to that
of other index-based linear bandit algorithms.

\section{Theoretical Results}\label{sec:theory}

\subsection{Quasi-optimism and prediction error}
\label{subsec:quasi-optimistic-error-control}

We first define the standard self-normalized confidence event and the confidence radius.
\[
\Ecal_\delta
:=
\left\{
\forall t\ge1:
\norm{\widehat\theta_t-\theta_*}_{V_t}
\le
\beta_t(\delta)
\right\},
\qquad
\beta_t(\delta)
:=
\sqrt{\lambda}S
+
R\sqrt{
2\log\!\left(
\frac{\det(V_t)^{1/2}}
{\det(\lambda I_d)^{1/2}\delta}
\right)}.
\]
By the self-normalized martingale inequality~\citep{abbasi2011improved},
\(\PP(\Ecal_\delta)\ge 1-\delta\).  
On the event \(\Ecal_\delta\), for all \(t\ge1\) and
\(x\in\RR^d\),
\(|x^\top(\widehat\theta_t-\theta_*)|
\le \beta_t(\delta)\norm{x}_{V_t^{-1}}\); this is the usual confidence-based bonus used by the
\LinUCB{}\,/\,\OFUL analysis.
The \EQOL bonus may be smaller than this \UCB bonus.  
In particular,
the quadratic branch in the  \EQOL bonus can be smaller than the linear \UCB bonus on actions with small self-normalized uncertainty. 
Therefore, the \EQOL index need not be optimistic, and the
usual proof step
\(x^\top\theta_*\le x^\top\widehat\theta_t+\textit{bonus}\)
does not hold directly.  
The key observation is that this loss of optimism is structured: 
it can be bounded by an explicit residual error term depending on
\(c_{1,t}\) and \(c_{2,t}\).

The following lemma formalizes this point. It shows that the prediction error
can be upper-bounded by the \EQOL{} bonus plus an explicit residual term.
The term $\beta_t(\delta)^2/(4c_{1,t})$ is the residual incurred by using the
quadratic branch, 
while
$(\beta_t(\delta)-c_{2,t})_+\norm{x}_{V_t^{-1}}$ is the residual incurred
when the linear cap is below the confidence radius.
This residual bound underlies the regret analysis in \pref{sec:regret_analysis}.

\vspace{0.1cm}
\begin{lemma}[Error bound with quasi-optimism bonus]
\label{lem:quasi-compensation}
Fix \(t\ge1\), \(c_{1,t}>0\), and \(c_{2,t}\in(0,\infty]\).  
On the event $\Ecal_\delta$, which holds with probability at least
$1-\delta$, for every $x\in\RR^d$,
\[
x^\top(\widehat\theta_t-\theta_*)
\le
\left(c_{1,t}\norm{x}_{V_t^{-1}}^2\, 
\wedge\,
c_{2,t}\norm{x}_{V_t^{-1}}\right)
+
\left(
\frac{\beta_t(\delta)^2}{4c_{1,t}}
\vee
\left[
\left(\beta_t(\delta)-c_{2,t}\right)_+
\norm{x}_{V_t^{-1}}
\right]
\right).
\]
\end{lemma}

The lemma gives an analytic view of quasi-optimism: although the
\EQOL bonus may be smaller than the usual confidence-radius bonus, 
the resulting prediction error remains controlled through an explicit residual term.  
At the same time, quasi-optimism is not merely a way to shrink the exploration bonus.
It also induces a different geometric interpretation of exploration, which we discuss next.

\begin{figure}[t]
    \centering
    \includegraphics[width=0.95\linewidth]{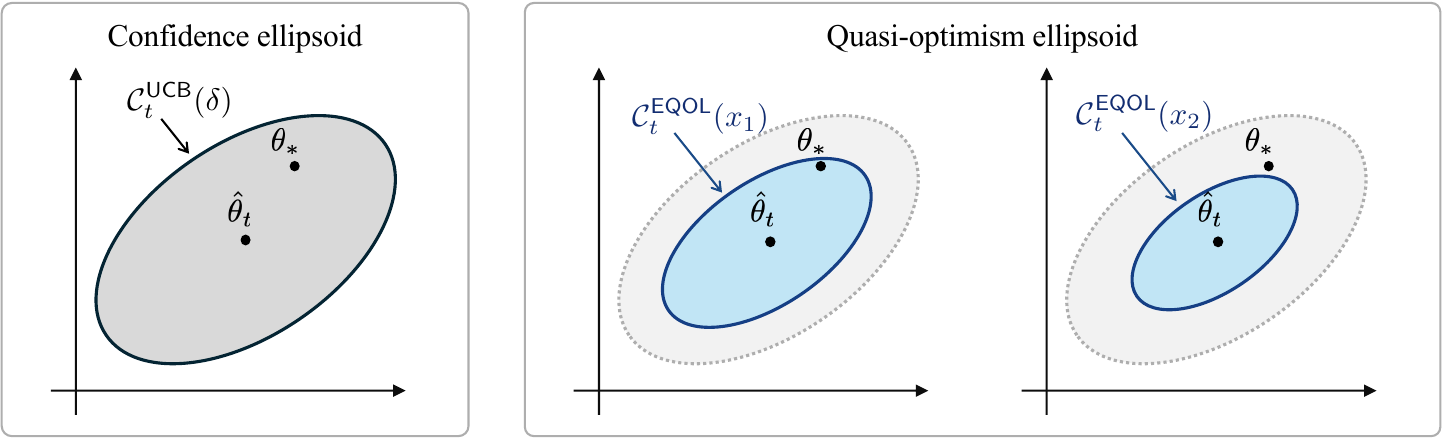}
    \caption{\textbf{Geometry of \LinUCB{} and \EQOL{}.}
At round $t$, \LinUCB{} uses a single confidence ellipsoid
$\Ccal_t^{\UCB}(\delta)$ shared by all actions, whereas \EQOL{}
induces action-dependent ellipsoids $\Ccal_t^{\EQOL}(x)$
whose radii depend on $\norm{x}_{V_t^{-1}}$.
Although these ellipsoids need not contain $\theta_*$ with high
probability, \EQOL{} can reduce over-exploration in practice
while retaining provable regret guarantees.
}
\label{fig:EQOL-set}
\end{figure}

\subsection{Geometry of quasi-optimism in linear bandits: action-dependent ellipsoids}
\label{subsec:geometry-quasi-optimism}

To understand the principle behind \EQOL{}, it is useful to compare
its geometry with the standard confidence ellipsoid used by \LinUCB (\OFUL), 
defined as
\[
\Ccal_t^{\UCB}(\delta)
:=
\left\{
\theta\in\RR^d:
\norm{\theta-\widehat\theta_t}_{V_t}
\le
\beta_t(\delta)
\right\}.
\]
Equivalently, under the change of variables
\(z=V_t^{1/2}(\theta-\widehat\theta_t)\), this set becomes the Euclidean ball
\(\norm{z}_2\le\beta_t(\delta)\).  
Therefore, the \LinUCB index admits the
support-function representation
\[
\text{\LinUCB index:}\enskip
x^\top\widehat\theta_t
+
\beta_t(\delta)\norm{x}_{V_t^{-1}}
=
\max_{\theta\in\Ccal_t^{\UCB}(\delta)}
x^\top\theta .
\]
Thus, \LinUCB{} implements optimism over a confidence ellipsoid
whose radius $\beta_t(\delta)$ in the $V_t$-norm is common to all actions.
On the other hand, \EQOL has a different geometry.  Define the
action-dependent radius
\[
\gamma_t(x)
:=
\left(c_{1,t}\norm{x}_{V_t^{-1}}\right)\wedge c_{2,t}.
\]
Then the \EQOL bonus satisfies
$
\big(c_{1,t}\norm{x}_{V_t^{-1}}^2\big)
\wedge
\big(c_{2,t}\norm{x}_{V_t^{-1}}\big)
=
\gamma_t(x)\norm{x}_{V_t^{-1}} .
$
Hence, for a given action $x$, the \EQOL{} bonus induces the
action-dependent ellipsoid
\[
\Ccal_t^{\EQOL}(x)
:=
\left\{
\theta\in\RR^d:
\norm{\theta-\widehat\theta_t}_{V_t}
\le
\gamma_t(x)
\right\}.
\]
Note that unlike \(\Ccal_t^{\UCB}(\delta)\), this set $\Ccal_t^{\EQOL}(x)$ should not be interpreted as a proper confidence set, since it need not contain \(\theta_*\) with high probability.%
\footnote{Another difference is that, at face value,
\(\Ccal_t^{\EQOL}(x)\) need not depend on \(\delta\).  
In the regret analysis, we allow the coefficients \((c_{1,t},c_{2,t})\) to depend on
the target confidence level \(\delta\), which induces a corresponding
\(\delta\)-dependence.}
Nevertheless, the \EQOL index has the representation
\[
\begin{aligned}
\text{\EQOL index:}\enskip
x^\top\widehat\theta_t
+
\left(c_{1,t}\norm{x}_{V_t^{-1}}^2\,
\wedge\,
c_{2,t}\norm{x}_{V_t^{-1}}\right) 
 =
\max_{\theta\in\Ccal_t^{\EQOL}(x)}
x^\top\theta .
\end{aligned}
\]
This action-dependent radius provides the unique geometric meaning of quasi-optimism.
Unlike \LinUCB, the \EQOL index is not optimism over a single fixed confidence set.
Rather, it evaluates each action using an ellipsoid whose radius depends on the
self-normalized uncertainty of that action.
For actions with small \(\norm{x}_{V_t^{-1}}\), the effective radius is
\(c_{1,t}\norm{x}_{V_t^{-1}}\), producing a quadratic bonus.  For actions with
large \(\norm{x}_{V_t^{-1}}\), the radius is capped at \(c_{2,t}\), producing a
linear bonus.


\subsection{Regret analysis}\label{sec:regret_analysis}

We now derive regret guarantees for \EQOL. 
Since the \EQOL index need not be optimistic, the missing optimism is accounted for by the residual term in \pref{lem:quasi-compensation}. 
Summing the exploration bonuses and the residual terms gives the general regret bound.
The result separates the regret into two parts: the exploration cost paid by the
\EQOL bonus itself, and the residual cost of using a bonus that may be
smaller than the \UCB bonus.


\vspace{0.1cm}
\begin{theorem}[General regret bound for \EQOL]
\label{thm:EQOL-max-master}
Let \EQOL be run with deterministic sequences
\(\{c_{1,t}\}_{t\ge1}\subset(0,\infty)\) and
\(\{c_{2,t}\}_{t\ge1}\subset(0,\infty]\).  Then, for every
\(T\ge1\) and every \(\delta\in(0,1)\), with probability at least
\(1-\delta\),
\[
\begin{aligned}
\Reg(T)
&\le
2
\underbrace{\sum_{t=1}^T
\left(c_{1,t}\norm{x_t}_{V_t^{-1}}^2\,
\wedge\,
c_{2,t}\norm{x_t}_{V_t^{-1}}\right)
}_{\textnormal{Exploration cost}}
+
2
\underbrace{\sum_{t=1}^T
\left(
\frac{\beta_t(\delta)^2}{4c_{1,t}}
\vee
\frac{L}{\sqrt{\lambda}}
\left(\beta_t(\delta)-c_{2,t}\right)_+
\right)}_{\textnormal{Quasi-optimistic residual}}.
\end{aligned}
\]
\end{theorem}

\textbf{Discussion of \pref{thm:EQOL-max-master}.} The two terms in \pref{thm:EQOL-max-master} clarify the roles of the two
branches of the bonus.  The coefficient \(c_{1,t}\) controls the basic tradeoff
\begin{equation*}
\sum_t c_{1,t}\norm{x_t}_{V_t^{-1}}^2
\qquad\text{versus}\qquad
\sum_t \frac{\beta_t(\delta)^2}{c_{1,t}},
\end{equation*}
which is responsible for the minimax regret guarantee.  
The coefficient \(c_{2,t}\)
controls how much of the \UCB-style linear confidence radius is retained.  
If
\(c_{2,t}\ge\beta_t(\delta)\), 
the under-optimism caused by capping disappears; 
if \(c_{2,t}\)
is smaller, \((\beta_t(\delta)-c_{2,t})_+\) quantifies the cost of capping the
linear branch below the confidence radius.


For the following corollaries, we state a deterministic envelope using standard
elliptical-potential bounds.  Define, for \(t\ge1\),
\[
\mathsf D_t
:=
d \left(1+\frac{L^2}{\lambda}\right)
\log\left(1+\frac{tL^2}{\lambda d}\right),
\quad
\overline\beta_t(\delta)
:=
\sqrt{\lambda}S
+
R\sqrt{d\log\Big(1+\frac{tL^2}{\lambda d}\Big) + 2\log(1/\delta)}.
\]

\vspace{0.1cm}
\begin{corollary}[Deterministic high-probability envelope]
\label{cor:EQOL-max-envelope}
Assume that $c_{1,t}$ and $c_{2,t}$ are nondecreasing.
Then, with probability at least \(1-\delta\),
\[
\begin{aligned}
\Reg(T)
&\le
2\left[
c_{1,T}\mathsf D_T
\wedge
c_{2,T}\sqrt{T\mathsf D_T}
\right] 
+
2\sum_{t=1}^T
\left(
\frac{\overline\beta_T(\delta)^2}{4c_{1,t}}
\vee
\frac{L}{\sqrt{\lambda}}
\left(\overline\beta_T(\delta)-c_{2,t}\right)_+
\right).
\end{aligned}
\]
\end{corollary}

The monotonicity assumption is only for clear exposition.  
For arbitrary coefficients,
one can replace \(c_{1,T}\) and \(c_{2,T}\) by
\(\max_{1\le t\le T}c_{1,t}\) and \(\max_{1\le t\le T}c_{2,t}\), respectively.
In particular, if \(c_{2,t}\ge \overline\beta_t(\delta)\) for all \(t\le T\),
then the cap residual in \pref{thm:EQOL-max-master} vanishes because
\(\beta_t(\delta)\le\overline\beta_t(\delta)\le c_{2,t}\).
Applying the same exploration-cost bound as above yields
\[
\Reg(T)
\le
2\left[
c_{1,T}\mathsf D_T
\wedge
c_{2,T}\sqrt{T\mathsf D_T}
\right]
+
\frac{\overline\beta_T(\delta)^2}{2}
\sum_{t=1}^T\frac{1}{c_{1,t}}.
\]


We now choose the schedules.  The gap-independent schedule sets the linear cap at the confidence-radius scale, 
\(c_{2,t}=\overline\beta_t(\delta)\), 
so that no linear-cap residual remains.  
The quadratic coefficient \(c_{1,t}\) is then chosen to balance the exploration cost and the residual term.

\vspace{0.1cm}
\begin{corollary}[Gap-independent regret bound]
\label{cor:EQOL-gap-independent}
Assume \(L>0\).  Run \EQOL with
\[
c_{1,t}
=
\frac{\overline\beta_t(\delta)}{2}
\sqrt{\frac{t}{\mathsf D_t}},
\qquad
c_{2,t}
=
\overline\beta_t(\delta),
\]
Then, for every \(T\ge1\), with probability at least \(1-\delta\),
\[
\Reg(T)
\le
3\overline\beta_T(\delta)\sqrt{T\mathsf D_T}\,.
\]
Consequently, for any fixed confidence level \(\delta\), $\Reg(T)=\widetilde{\mathcal{O}}(d\sqrt T)$.
\end{corollary}

\pref{cor:EQOL-gap-independent} gives the standard
\(\mathcal{O}(d\sqrt{T}\log T)\) high-probability regret bound
for the capped quasi-optimistic index at any fixed confidence level.
The uncapped quadratic index of \citet{hung2021reward} achieves
the same order, although their analysis does not establish the
contextual gap-dependent guarantees derived below~(Corollaries~\ref{cor:EQOL-uniform-contextual-gap-max} and~\ref{cor:EQOL-minimax-and-uniform-gap}).
For the linear bandit extension of \citet{simchi2023regret},
the stated worst-case expected-regret bound is
\(\mathcal{O}(d^{3/2-\alpha}T^\alpha(\log T)^2)\)
for \(\alpha\in[1/2,1)\) and \(T\ge d\), which specializes to
\(\mathcal{O}(d\sqrt{T}(\log T)^2)\) at \(\alpha=1/2\).
For a given horizon \(T\ge2\), running \EQOL with \(\delta=1/T\)
and using the boundedness of instantaneous regret yields
\(\mathcal{O}(d\sqrt{T}\log T)\) expected regret,
improving the logarithmic dependence by one factor of \(\log T\)
relative to that stated~bound.

The general theorem also gives instance-dependent guarantees.  For
\(x\in\Xcal_t\), define the contextual gaps in round $t$ as
\[
\Delta_t(x)
:=
x_t^{\star\top}\theta_*-x^\top\theta_*,
\qquad
\Delta_t:=\Delta_t(x_t).
\]
The next result separates rounds according to whether the realized gap is below
or above the residual scale \(\overline\beta_t(\delta)^2/c_{1,t}\).  When the
gap is large, selecting a suboptimal action forces its self-normalized
uncertainty to be large, and the elliptical-potential bound controls how often
this can happen.


\vspace{0.1cm}
\begin{theorem}[Gap-dependent bound]
\label{thm:EQOL-contextual-gap-max}
Assume \(c_{2,t}\ge \overline\beta_t(\delta)\) for all \(t\le T\).  Then, with
probability at least \(1-\delta\),
\[
\begin{aligned}
\Reg(T)
&\le
\sum_{t=1}^T
\frac{\overline\beta_t(\delta)^2}{c_{1,t}}
\ind\left\{
0<\Delta_t
\le
\frac{\overline\beta_t(\delta)^2}{c_{1,t}}
\right\} 
+
16
\!\!\!\!\!\!\!\!\!
\sum_{\substack{1\le t\le T:\\
\Delta_t>\overline\beta_t(\delta)^2/c_{1,t}}}
\!\!\!\!\!\!\!\!\!
\frac{c_{2,t}^2\norm{x_t}_{V_t^{-1}}^2}{\Delta_t}.
\end{aligned}
\]
\end{theorem}


A simpler consequence is obtained under a uniform positive contextual gap.  Define
\[
\Delta_{\min,T}
:=
\inf\left\{
\Delta_t(x):
1\le t\le T,\ x\in\Xcal_t,\ \Delta_t(x)>0
\right\},
\]
with the convention \(\inf\varnothing=+\infty\).
Note that if the set of positive gaps is empty, all available actions are optimal
at every round, and $\Reg(T)=0$.

\vspace{0.1cm}
\begin{corollary}[Regret bound under a uniform positive gap]
\label{cor:EQOL-uniform-contextual-gap-max}
Assume \(c_{2,t}\ge \overline\beta_t(\delta)\) for all \(t\le T\).
On an event of probability at least \(1-\delta\), the following holds
whenever \(0<\Delta_{\min,T}<+\infty\):
\[
\Reg(T)
\le
\overline\beta_T(\delta)^2
\sum_{t=1}^T
\frac{
\ind\left\{
c_{1,t}
\le
\overline\beta_T(\delta)^2/\Delta_{\min,T}
\right\}
}{c_{1,t}}
+
\frac{
16(\max_{1\le t\le T}c_{2,t})^2
}{
\Delta_{\min,T}
}
\mathsf D_T.
\]
If \(c_{2,t}\) is nondecreasing, then
\(\max_{1\le t\le T}c_{2,t}=c_{2,T}\).
\end{corollary}

Applying the preceding corollary with the coefficient schedules from
\pref{cor:EQOL-gap-independent} yields the following simultaneous guarantees.

\vspace{0.1cm}
\begin{corollary}[Minimax gap-independent and uniform gap-dependent bounds]
\label{cor:EQOL-minimax-and-uniform-gap}
Assume \(L>0\).  Run \EQOL with the same schedule as in
\pref{cor:EQOL-gap-independent}.
On an event of probability at least \(1-\delta\), the following holds
whenever \(\Delta_{\min,T}>0\):
$\Reg(T)
\le
\frac{
24\overline\beta_T(\delta)^2\mathsf D_T
}{
\Delta_{\min,T}
}.$
Combining this with \pref{cor:EQOL-gap-independent}, the same run of \EQOL
satisfies
\[
\Reg(T)
\le
3\overline\beta_T(\delta)\sqrt{T\mathsf D_T}
\wedge
\frac{
24\overline\beta_T(\delta)^2\mathsf D_T
}{
\Delta_{\min,T}
}.
\]
\end{corollary}

Thus, with gap-agnostic coefficient schedules, a single run of
\EQOL{} achieves
$
\Reg(T)
= \widetilde{\mathcal{O}}(d\sqrt T)
\wedge \widetilde{\mathcal{O}}\!\left(\frac{d^2}{\Delta_{\min,T}}\right)
$ 
for fixed $L,S,R,\lambda$ and $\delta$.

\paragraph{Matching lower bound.}
The quadratic dimension dependence in the gap-dependent guarantee is
unavoidable when the action-set size is unrestricted.

\vspace{0.1cm}
\begin{theorem}[Gap-dependent minimax lower bound]
\label{thm:EQOL-gap-lower}
There is a universal constant \(c>0\) such that, for all integers
\(d\ge2\) and \(T\ge1\) and every \(\Delta\in(0,1/4]\), there exist a finite action set
\(\Xcal\subset\{x\in\RR^d:\norm{x}_2\le1\}\), with
\(\lvert\Xcal\rvert\le2^{d+1}\), and a finite parameter family
\(\Theta\subset\{\theta\in\RR^d:\norm{\theta}_2\le1\}\) such that the
following holds.  Set \(\Xcal_t=\Xcal\) at every round and use independent
standard Gaussian noise.  Every \(\theta\in\Theta\) has a unique optimal
action and \(\Delta_{\min,T}=\Delta\), and every algorithm satisfies
\begin{equation*}
\label{eq:EQOL-gap-lower}
\sup_{\theta\in\Theta}\EE_\theta[\Reg(T)]
\ge c \cdot \min\left\{T,\ d\sqrt T,\ \frac{d^2}{\Delta}\right\}.
\end{equation*}
The algorithm may be randomized and may know \(T\), \(\Delta\), \(\Xcal\),
and \(\Theta\).  In particular, the lower bound is
\(\Omega(d^2/\Delta)\) when \(T\ge d^2/\Delta^2\).
\end{theorem}

With $L=S=R=1$, we have $\Reg(T)\le2T$.
Applying \pref{cor:EQOL-minimax-and-uniform-gap} with
$\delta=(T+1)^{-2}$ therefore yields, for fixed $\lambda>0$,
an expected regret upper bound of
$\widetilde{\mathcal{O}}\big(
T\wedge d\sqrt T\wedge d^2/\Delta
\big)$
over instances satisfying $\Delta_{\min,T}\ge\Delta$ almost surely.
This matches the lower bound in \pref{thm:EQOL-gap-lower},
up to logarithmic factors.
Thus, both the gap-independent and gap-dependent guarantees are
minimax optimal up to logarithmic factors 
when no restriction is imposed on the number of actions.


\paragraph{Necessity of the linear cap.}
For the quadratic coefficient schedule in
\pref{cor:EQOL-gap-independent}, removing the linear cap can
cause persistent over-exploration even on noiseless instances
with a fixed positive gap.
The following algorithm-specific lower bound quantifies this behavior.

\vspace{0.1cm}
\begin{theorem}[The linear cap is necessary for gap-dependent bounds]
\label{thm:EQOL-cap-necessity}
Fix \(d\ge1\), \(T\ge 4d\), \(L=1\), and \(\lambda=1\).  Let \EQOL be run
with nondecreasing deterministic schedules \(\{c_{1,t}\}_{t\ge1}\) and
\(\{c_{2,t}\}_{t\ge1}\subset(0,\infty]\).  Fix \(\Delta>0\) such that
\(\Delta\sqrt d\le S\), and define
$m:=
\big\lfloor
\frac{c_{1,\lfloor T/2\rfloor}}{2\Delta}
\wedge
\frac{c_{2,\lfloor T/2\rfloor}^2}{16\Delta^2}
\wedge
\frac{T}{4d}
\big\rfloor ,
$
where the second term is interpreted as \(+\infty\) if
\(c_{2,\lfloor T/2\rfloor}=+\infty\).  If \(m\ge1\), then there exists a
noiseless linear contextual bandit instance with uniform positive gap
\(\Delta\) such that $\Reg(T)\ge d\Delta m$.
Consequently,
\[
\Reg(T)
=
\Omega\left(
d
\left[
c_{1,\lfloor T/2\rfloor}
\wedge
\frac{c_{2,\lfloor T/2\rfloor}^2}{\Delta}
\wedge
\frac{T\Delta}{d}
\right]
\right).
\]
\end{theorem}

In particular, if \(c_{2,t}=+\infty\), the bound becomes
\[
\Reg(T)=\Omega\!\left(
d\,c_{1,\lfloor T/2\rfloor}\wedge T\Delta
\right)
\]
whenever \(m\ge1\).
For the gap-independent schedule of \pref{cor:EQOL-gap-independent},
used with a fixed positive noise bound \(R\), we have
\(c_{1,t}=\Theta(\sqrt t)\) for fixed model parameters and
confidence level.  
Hence, for sufficiently large \(T\), removing
the cap can yield \(\Omega(d\sqrt T)\) regret even on a noiseless
instance with a fixed positive gap.
Thus, for this schedule, the linear cap prevents persistent
over-exploration and restores gap-dependent behavior.


\section{Experiments}
\label{sec:experiment}

We evaluate whether quasi-optimistic exploration improves empirical
performance.
We compare \EQOL with \LinUCB~\citep{abbasi2011improved},
\LinTS~\citep{agrawal2013thompson,abeille2017linear},
\LinPHE~\citep{kveton2020perturbed},
\QGLOC~\citep{jun2017scalable}, and
\UCBL~\citep{simchi2023regret}.

\vspace{-0.2cm}
\paragraph{Coefficient  selection and comparison protocol.}
We aim to provide a fair comparison by fixing all coefficient rules before
the reported experiments, following theoretical prescriptions or explicitly
declared choices within the analyzed coefficient  families.
We do not perform performance-based coefficient tuning or introduce
configuration-specific multipliers for coefficients.
This protocol reflects online deployment, where tuning requires additional
interactions that incur a reward cost, or a separate validation environment
that may not be available.
Shared inputs are \(R=S=1\), \(\delta=0.05\), and \(\lambda=1\), where
applicable.
\EQOL uses exactly the schedule prescribed by
Corollary~\ref{cor:EQOL-gap-independent}.
For all baselines, we likewise fix coefficient schedules based on their
respective theoretical analyses, including explicit choices within
the analyzed families where applicable.

These theory-guided choices do not imply that every benchmark satisfies
every assumption of the corresponding source theorem.
For example, the original \LinPHE analysis assumes bounded rewards,
whereas our synthetic benchmarks involve Gaussian reward noise.
Our centered, sub-Gaussian adaptation preserves its core exploration
principle of repeatedly fitting a model to randomly perturbed history;
however, we do not claim that the original regret guarantee
automatically extends to this setting.
Appendix~\ref{app:experiment-details} provides all coefficient schedules,
implementation adaptations, and applicability qualifications,
including the MovieLens model misspecification.
This protocol aims to provide a controlled comparison under common
experimental conditions while retaining each method's core
exploration mechanism.

\vspace{-0.2cm}
\paragraph{Experimental setup.}
In the synthetic benchmark, \(K\) arms are sampled independently from
\(\Ncal(0,I_d)\) once and held fixed for \(T=1000\) rounds.
We use \(K\in\{20,40,80,160\}\) and \(d\in\{10,20,30,40\}\),
sample \(\theta_*\) uniformly from the unit sphere, and observe
\(y_t=x_t^\top\theta_*+\eta_t\), with independent
\(\eta_t\sim\Ncal(0,1)\).
For MovieLens 100K~\citep{harper2015movielens}, truncated-SVD user and movie
embeddings of rank \(r\in\{5,6,7,8\}\) yield outer-product features of
dimension \(d=r^2\in\{25,36,49,64\}\).
Each replication fixes \(K\in\{200,500,1000,1500\}\) candidate movies,
samples a user uniformly each round, and runs for \(T=2000\).
Rewards are clipped reconstructed ratings, normalized to \([0,1]\)
for updates; regret is reported on the original rating scale.
Each configuration uses \(20\) independent replications.
Curves report mean cumulative pseudo-regret, with shading equal to one
sample standard deviation across replications, not a confidence interval.

\begin{figure}[t]
    \centering
    \includegraphics[width=\textwidth]{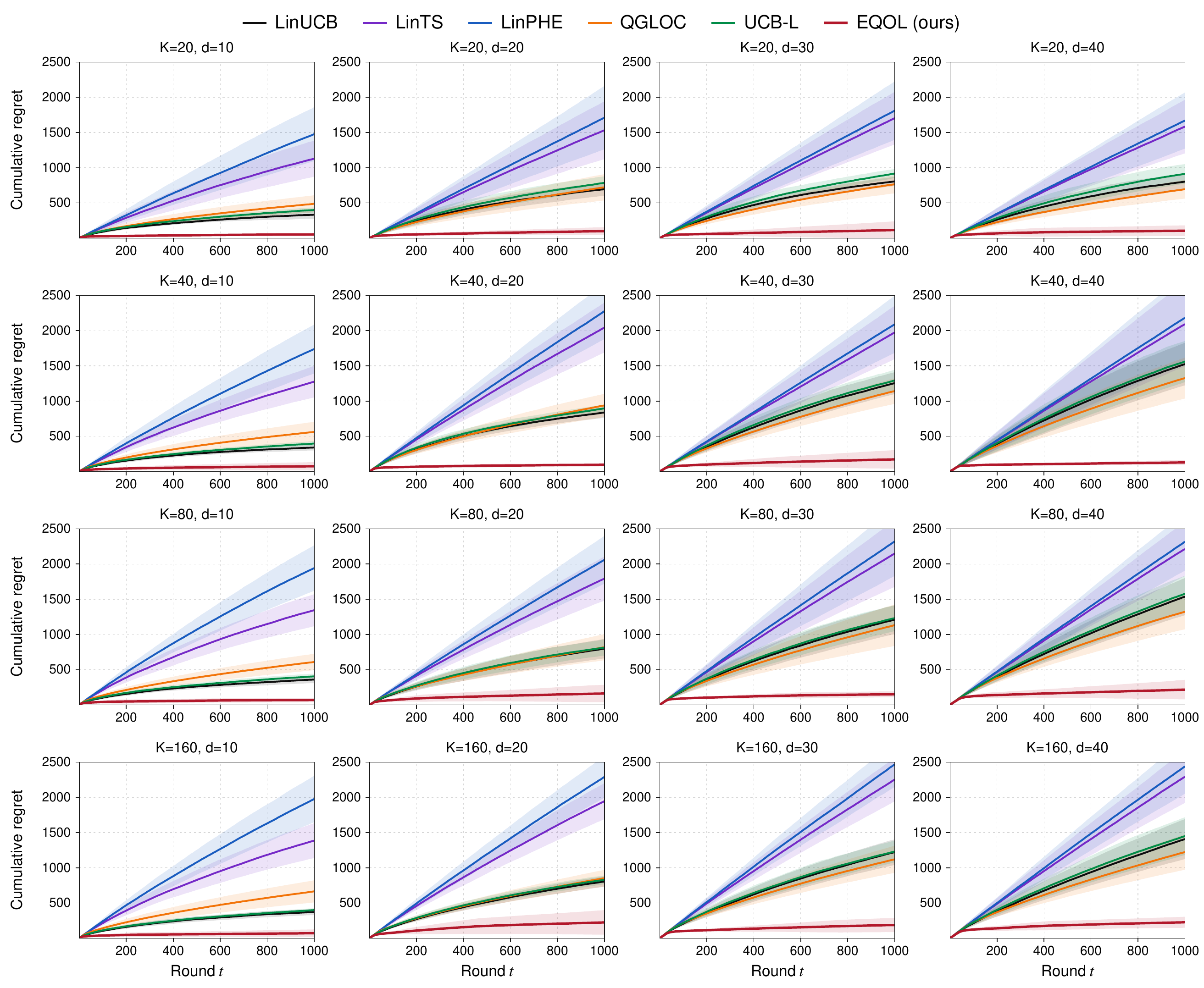}
    \vspace{-0.4cm}
    \caption{\textbf{Synthetic linear bandits with fixed action sets.}
    Curves show mean cumulative pseudo-regret over \(T=1000\) rounds;
    shading indicates one sample standard deviation across \(20\) replications. 
    Under the theoretically specified coefficient settings, the experiments show that \EQOL
    achieves the lowest mean regret in all \(16\)~configurations.}
    \label{fig:synthetic_experiment}
\end{figure}

\begin{figure}[t]
    \centering
    \includegraphics[width=\textwidth]{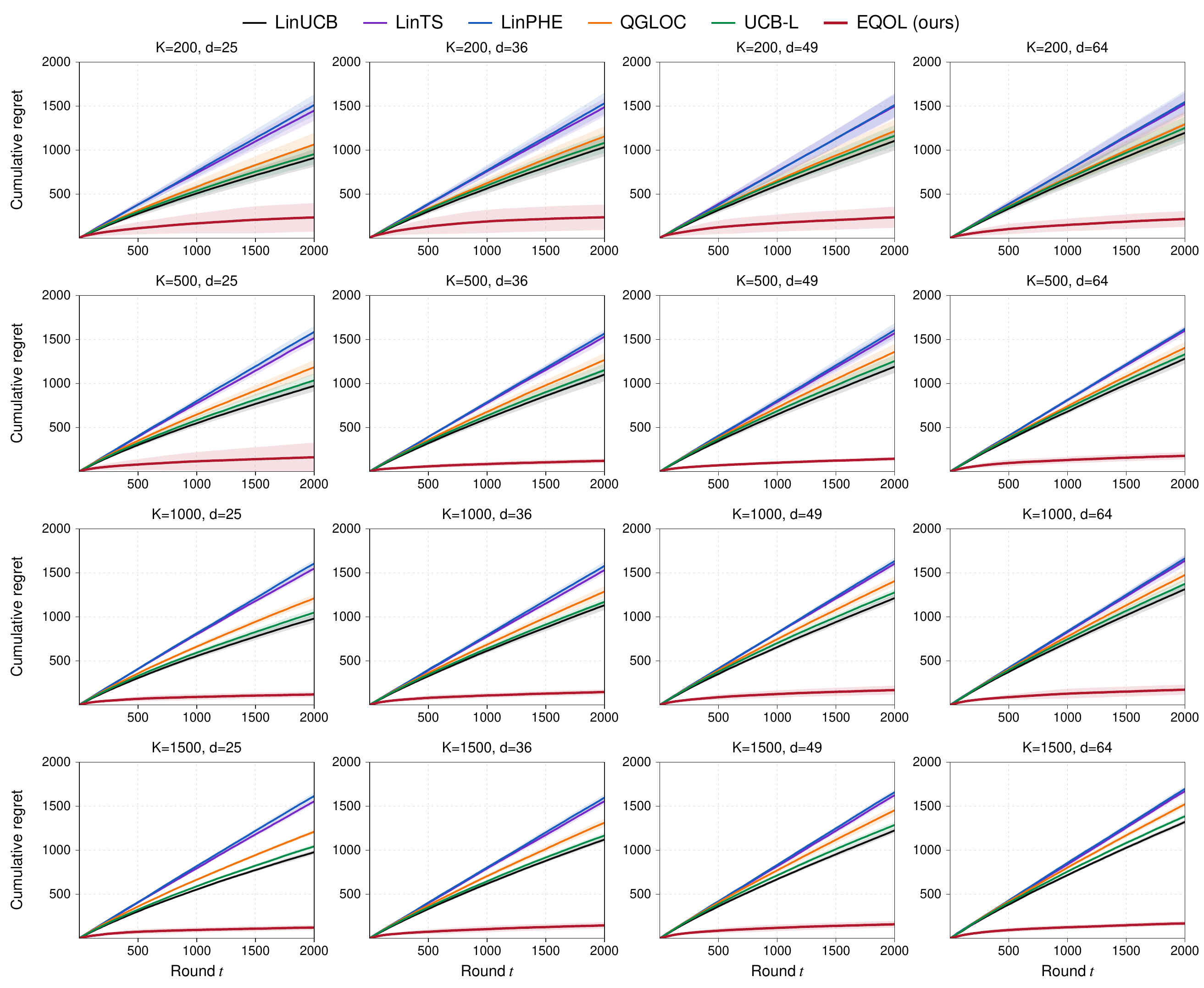}
    \vspace{-0.4cm}
\caption{\textbf{Semi-synthetic contextual bandits based on MovieLens.}
Curves show mean cumulative pseudo-regret on the original rating scale
over \(T=2000\) rounds; shading indicates one sample standard deviation
across \(20\) replications. Under the theoretically specified coefficient
settings, \EQOL achieves the lowest mean regret in all \(16\) configurations.}
    \label{fig:movielens_experiment}
\end{figure}

\vspace{-0.2cm}
\paragraph{Experimental results.}
Figures~\ref{fig:synthetic_experiment} and~\ref{fig:movielens_experiment}
show that \EQOL achieves the lowest mean  cumulative pseudo-regret
in all \(16\) configurations of each benchmark.
Appendix~\ref{app:additional experiment} extends the comparison to an
oblivious, time-varying Gaussian benchmark with changing context geometry.
\EQOL again has the lowest mean  regret in all \(16\) configurations.
Appendix~\ref{app:bonus-comparison} records cumulative selected bonuses for
\LinUCB, \QGLOC, \UCBL, and \EQOL.
The smaller \EQOL bonuses are consistent with reduced exploration incentives
in well-measured directions.
Overall, the results demonstrate the performance gains of \EQOL under a common protocol
without performance-based coefficient tuning.

\section{Conclusion}
\label{sec:conclusion}

The theoretical and empirical results together point to quasi-optimism as a promising alternative exploration paradigm for linear contextual bandits.
It provides a foundation for an underexplored algorithmic framework. 
Our results suggest that quasi-optimism offers a compelling route toward exploration in linear bandits that is both provably and practically efficient.
The matching lower bound shows that the gap-independent and gap-dependent guarantees are minimax optimal up to logarithmic factors.
The results in this work are restricted to the linear reward model.
Extending the quasi-optimism principle to a more general function approximation setting would be an interesting direction of future research.

\section*{Acknowledgments}
\vspace{-0.1cm}
This work was supported by the National
Research Foundation of Korea (NRF) grant and the Institute of Information \& Communications Technology Planning \& Evaluation (IITP) grant both funded by the Korea
government (MSIT) (No. RS-2022-NR071853, RS-2023-00222663, RS-2025-25463302, RS-2026-25507282, RS-2026-25613008).

\clearpage
\bibliographystyle{plainnat}
\bibliography{references}

\newpage

\appendix

\section{Proof of Main Results}
\label{app:proof}

In this section, we prove lemmas, theorems, and corollaries in the main paper.

\begin{itemize}
    \item We first provide and prove \pref{lem:onestep-EQOL-max} in this section.
    \item \pref{thm:EQOL-max-master} and Corollaries~\ref{cor:EQOL-max-envelope}--\ref{cor:EQOL-gap-independent} are proved in \pref{app:proof of EQOL-max-master}.
    \item \pref{thm:EQOL-contextual-gap-max} and Corollaries~\ref{cor:EQOL-uniform-contextual-gap-max}--\ref{cor:EQOL-minimax-and-uniform-gap} are proved in \pref{app:proof of EQOL-contextual-gap-max}.
    \item \pref{thm:EQOL-gap-lower} is proved in \pref{app:proof of EQOL-gap-lower}.
    \item \pref{thm:EQOL-cap-necessity} is proved in \pref{app:proof of EQOL-cap-necessity}.
    \item \pref{lem:quasi-compensation} is proved in \pref{app:proof of quasi-compensation}.
\end{itemize}

Recall the concentration event
\[
\Ecal_\delta
:=
\left\{
\forall t\ge1:
\norm{\widehat\theta_t-\theta_*}_{V_t}
\le
\beta_t(\delta)
\right\},
\qquad
\beta_t(\delta)
:=
\sqrt{\lambda}S
+
R\sqrt{
2\log\!\left(
\frac{\det(V_t)^{1/2}}
{\det(\lambda I_d)^{1/2}\delta}
\right)},
\]
where $\PP(\Ecal_\delta) \ge 1 - \delta$ by Theorem 2 of \citet{abbasi2011improved}.
To establish guarantees that hold with probability at least $1-\delta$,
it suffices to prove the claims on $\Ecal_\delta$.
The following lemma constitutes the backbone of the proofs of \pref{thm:EQOL-max-master} and \pref{thm:EQOL-contextual-gap-max}.

\begin{lemma}[One-step regret bound]
\label{lem:onestep-EQOL-max}
Let $
x_t\in\argmax_{x\in\Xcal_t}
\left\{
x^\top\widehat\theta_t
+
\left(c_{1,t}\norm{x}_{V_t^{-1}}^2\right)
\wedge
\left(c_{2,t}\norm{x}_{V_t^{-1}}\right)
\right\}$.
Then, on \(\Ecal_\delta\), for every \(t\ge1\),
\[
\begin{aligned}
x_t^{\star\top}\theta_*-x_t^\top\theta_*
&\le
2\left[
\left(c_{1,t}\norm{x_t}_{V_t^{-1}}^2\right)
\wedge
\left(c_{2,t}\norm{x_t}_{V_t^{-1}}\right)
\right] 
+
2\left(
\frac{\beta_t(\delta)^2}{4c_{1,t}}
\vee
\frac{L}{\sqrt{\lambda}}
\left(\beta_t(\delta)-c_{2,t}\right)_+
\right).
\end{aligned}
\]
\end{lemma}

\begin{proof}[\pfref{lem:onestep-EQOL-max}]
By \pref{lem:quasi-compensation},
\[
\begin{aligned}
x_t^{\star\top}\theta_*
&\le
x_t^{\star\top}\widehat\theta_t
+
\left(c_{1,t}\norm{x_t^\star}_{V_t^{-1}}^2\right)
\wedge
\left(c_{2,t}\norm{x_t^\star}_{V_t^{-1}}\right) 
+
\frac{\beta_t(\delta)^2}{4c_{1,t}}
\vee
\left[
\left(\beta_t(\delta)-c_{2,t}\right)_+
\norm{x_t^\star}_{V_t^{-1}}
\right].
\end{aligned}
\]
By the choice of \(x_t\) (i.e., $x_t\in\argmax_{x\in\Xcal_t}
\left\{
x^\top\widehat\theta_t
+
\left(c_{1,t}\norm{x}_{V_t^{-1}}^2\right)
\wedge
\left(c_{2,t}\norm{x}_{V_t^{-1}}\right)
\right\}$),
\[
\begin{aligned}
x_t^{\star\top}\widehat\theta_t
+
\left(c_{1,t}\norm{x_t^\star}_{V_t^{-1}}^2\right)
\wedge
\left(c_{2,t}\norm{x_t^\star}_{V_t^{-1}}\right) 
\le
x_t^\top\widehat\theta_t
+
\left(c_{1,t}\norm{x_t}_{V_t^{-1}}^2\right)
\wedge
\left(c_{2,t}\norm{x_t}_{V_t^{-1}}\right).
\end{aligned}
\]
Therefore,
\[
\begin{aligned}
x_t^{\star\top}\theta_*-x_t^\top\theta_*
&\le
x_t^\top(\widehat\theta_t-\theta_*)
+
\left(c_{1,t}\norm{x_t}_{V_t^{-1}}^2\right)
\wedge
\left(c_{2,t}\norm{x_t}_{V_t^{-1}}\right) \\
&\quad+
\left(
\frac{\beta_t(\delta)^2}{4c_{1,t}}
\vee
\left[
\left(\beta_t(\delta)-c_{2,t}\right)_+
\norm{x_t^\star}_{V_t^{-1}}
\right]
\right).
\end{aligned}
\]
Applying \pref{lem:quasi-compensation} again, now to \(x_t\), gives
\[
x_t^\top(\widehat\theta_t-\theta_*)
\le
\left(c_{1,t}\norm{x_t}_{V_t^{-1}}^2\right)
\wedge
\left(c_{2,t}\norm{x_t}_{V_t^{-1}}\right)
+
\left(
\frac{\beta_t(\delta)^2}{4c_{1,t}}
\vee
\left[
\left(\beta_t(\delta)-c_{2,t}\right)_+
\norm{x_t}_{V_t^{-1}}
\right]
\right).
\]
Combining the previous two displays yields
\[
\begin{aligned}
x_t^{\star\top}\theta_*-x_t^\top\theta_*
&\le 2\left[
\left(c_{1,t}\norm{x_t}_{V_t^{-1}}^2\right)
\wedge
\left(c_{2,t}\norm{x_t}_{V_t^{-1}}\right)
\right]\\
&\quad + 
\left(
\frac{\beta_t(\delta)^2}{4c_{1,t}}
\vee
\left[
\left(\beta_t(\delta)-c_{2,t}\right)_+
\norm{x_t^\star}_{V_t^{-1}}
\right]
\right)\\
&\quad +
\left(
\frac{\beta_t(\delta)^2}{4c_{1,t}}
\vee
\left[
\left(\beta_t(\delta)-c_{2,t}\right)_+
\norm{x_t}_{V_t^{-1}}
\right]
\right).
\end{aligned}
\]

Since \(V_t\succeq \lambda I_d\) and
\(\norm{x_t},\norm{x_t^\star}\le L\),
\[
\norm{x_t}_{V_t^{-1}}\le \frac{L}{\sqrt{\lambda}},
\qquad
\norm{x_t^\star}_{V_t^{-1}}\le \frac{L}{\sqrt{\lambda}}.
\]
Thus,
\[
\left(
\frac{\beta_t(\delta)^2}{4c_{1,t}}
\vee
\left[
\left(\beta_t(\delta)-c_{2,t}\right)_+
\norm{x_t}_{V_t^{-1}}
\right]
\right)
\le
\left(
\frac{\beta_t(\delta)^2}{4c_{1,t}}
\vee
\frac{L}{\sqrt{\lambda}}
\left(\beta_t(\delta)-c_{2,t}\right)_+
\right),
\]
and the same bound holds with \(x_t^\star\) in place of \(x_t\).  This proves the lemma.
\end{proof}

\subsection{Proof of \pref{thm:EQOL-max-master} and Corollaries~\ref{cor:EQOL-max-envelope}--\ref{cor:EQOL-gap-independent}}

In this section, we prove \pref{thm:EQOL-max-master} and its corollaries.

\label{app:proof of EQOL-max-master}

\begin{proof}[\pfref{thm:EQOL-max-master}]
The theorem is proved by taking the sum of the terms in \pref{lem:onestep-EQOL-max} over $T$ rounds.
\end{proof} 


\begin{proof}[\pfref{cor:EQOL-max-envelope}]
By the monotonicity of $\{c_{1, t}\}_t$ and $\{c_{2, t}\}_t$, one has $c_{1, t} \le c_{1, T}$ and $c_{2, t} \le c_{2, T}$ for all $1 \le t \le T$.

By \pref{thm:EQOL-max-master},
\begin{align}
\Reg(T)
&\le
2\sum_{t=1}^T
\left[
\left(c_{1,t}\norm{x_t}_{V_t^{-1}}^2\right)
\wedge
\left(c_{2,t}\norm{x_t}_{V_t^{-1}}\right)
\right] \nonumber \\
&\quad+
2\sum_{t=1}^T
\left(
\frac{\beta_t(\delta)^2}{4c_{1,t}}
\vee
\frac{L}{\sqrt{\lambda}}
\left(\beta_t(\delta)-c_{2,t}\right)_+
\right) \label{eq:cor1 1}.
\end{align}
For the first summation,
\[
\begin{aligned}
&\sum_{t=1}^T
\left[
\left(c_{1,t}\norm{x_t}_{V_t^{-1}}^2\right)
\wedge
\left(c_{2,t}\norm{x_t}_{V_t^{-1}}\right)
\right] \\
&\qquad\le
\left(
c_{1, T}
\sum_{t=1}^T\norm{x_t}_{V_t^{-1}}^2
\right)
\wedge
\left(
c_{2, T}
\sum_{t=1}^T\norm{x_t}_{V_t^{-1}}
\right).
\end{aligned}
\]
By the elliptical-potential bound (\pref{lem:elliptical potential}),
\[
\sum_{t=1}^T\norm{x_t}_{V_t^{-1}}^2
\le
\mathsf D_T,
\qquad
\sum_{t=1}^T\norm{x_t}_{V_t^{-1}}
\le
\sqrt{T\mathsf D_T}.
\]
Thus,
\begin{equation}
\sum_{t=1}^T
\left[
\left(c_{1,t}\norm{x_t}_{V_t^{-1}}^2\right)
\wedge
\left(c_{2,t}\norm{x_t}_{V_t^{-1}}\right)
\right]
\le
c_{1,T}\mathsf D_T
\wedge
c_{2,T}\sqrt{T\mathsf D_T}.
    \label{eq:cor1 2}
\end{equation}

For every \(t\le T\), by the determinant-trace inequality (\pref{lem:determinant trace inequality}),
\[
\beta_t(\delta)\le \overline\beta_T(\delta).
\]
Therefore,
\begin{equation}
\frac{\beta_t(\delta)^2}{4c_{1,t}}
\vee
\frac{L}{\sqrt{\lambda}}
\left(\beta_t(\delta)-c_{2,t}\right)_+
\le
\frac{\overline\beta_T(\delta)^2}{4c_{1,t}}
\vee
\frac{L}{\sqrt{\lambda}}
\left(\overline\beta_T(\delta)-c_{2,t}\right)_+.
    \label{eq:cor1 3}
\end{equation}
Combining Eq.\eqref{eq:cor1 1}, Eq.\eqref{eq:cor1 2}, and Eq.\eqref{eq:cor1 3} completes the proof.
\end{proof}


\begin{proof}[\pfref{cor:EQOL-gap-independent}]
Work on \(\Ecal_\delta\).
Since \(c_{2,t}=\overline\beta_t(\delta)\ge\beta_t(\delta)\),
the cap residual in \pref{thm:EQOL-max-master} vanishes.
Both schedules are nondecreasing: \(\overline\beta_t(\delta)\) is
nondecreasing, and \(t/\mathsf D_t\) is nondecreasing because
\(t/\log(1+at)\) is increasing for \(a>0\).
Using \pref{thm:EQOL-max-master} and the exploration-cost bound
in the proof of \pref{cor:EQOL-max-envelope}, we obtain
\[
\Reg(T)
\le
2\left[
c_{1,T}\mathsf D_T
\wedge
c_{2,T}\sqrt{T\mathsf D_T}
\right] 
+
\frac12
\sum_{t=1}^T
\frac{\overline\beta_t(\delta)^2}{c_{1,t}}.
\]
Using the definition of \(c_{1,t}\), the first term satisfies
\begin{align}
2\left[
c_{1,T}\mathsf D_T
\wedge
c_{2,T}\sqrt{T\mathsf D_T}
\right] 
&\le
2c_{1,T}\mathsf D_T \nonumber \\
&=
\overline\beta_T(\delta)\sqrt{T\mathsf D_T}.
\label{eq:minimax bound 1}
\end{align}
For the second term,
\[
\frac12
\sum_{t=1}^T
\frac{\overline\beta_t(\delta)^2}{c_{1,t}}
=
\sum_{t=1}^T
\overline\beta_t(\delta)
\sqrt{\frac{\mathsf D_t}{t}}.
\]
Since \(\overline\beta_t(\delta)\le\overline\beta_T(\delta)\) and
\(\mathsf D_t\le\mathsf D_T\) for \(t\le T\),
\begin{equation}
\sum_{t=1}^T
\overline\beta_t(\delta)
\sqrt{\frac{\mathsf D_t}{t}}
\le
\overline\beta_T(\delta)\sqrt{\mathsf D_T}
\sum_{t=1}^T\frac1{\sqrt t}
\le
2\overline\beta_T(\delta)\sqrt{T\mathsf D_T}.
\label{eq:minimax bound 2}
\end{equation}
Combining Eq.\eqref{eq:minimax bound 1} and Eq.\eqref{eq:minimax bound 2} proves
\[
\Reg(T)
\le
3\overline\beta_T(\delta)\sqrt{T\mathsf D_T}.
\]
\end{proof}

\subsection{Proof of \pref{thm:EQOL-contextual-gap-max} and Corollaries~\ref{cor:EQOL-uniform-contextual-gap-max}--\ref{cor:EQOL-minimax-and-uniform-gap}}
\label{app:proof of EQOL-contextual-gap-max}

In this section, we prove \pref{thm:EQOL-contextual-gap-max} and its corollaries.

\begin{proof}[\pfref{thm:EQOL-contextual-gap-max}]
Work on \(\Ecal_\delta\).  Since
\(c_{2,t}\ge \overline\beta_t(\delta)\ge\beta_t(\delta)\),
\[
\left(\beta_t(\delta)-c_{2,t}\right)_+=0.
\]
Therefore, \pref{lem:onestep-EQOL-max} gives
\[
\Delta_t
\le
2\left[
\left(c_{1,t}\norm{x_t}_{V_t^{-1}}^2\right)
\wedge
\left(c_{2,t}\norm{x_t}_{V_t^{-1}}\right)
\right]
+
\frac{\beta_t(\delta)^2}{2c_{1,t}}.
\]
Using \(\beta_t(\delta)\le\overline\beta_t(\delta)\),
\[
\Delta_t
\le
2\left[
\left(c_{1,t}\norm{x_t}_{V_t^{-1}}^2\right)
\wedge
\left(c_{2,t}\norm{x_t}_{V_t^{-1}}\right)
\right]
+
\frac{\overline\beta_t(\delta)^2}{2c_{1,t}}.
\]

If \(\Delta_t=0\), the round contributes no regret.  Suppose
\(\Delta_t>0\).  If
\[
\Delta_t
\le
\frac{\overline\beta_t(\delta)^2}{c_{1,t}},
\]
then the contribution of round \(t\) is bounded by the first term in the theorem.

Now suppose
\[
\Delta_t
>
\frac{\overline\beta_t(\delta)^2}{c_{1,t}}.
\]
Then
\[
\frac{\overline\beta_t(\delta)^2}{2c_{1,t}}
<
\frac{\Delta_t}{2}.
\]
Hence,
\[
\Delta_t
\le
2\left[
\left(c_{1,t}\norm{x_t}_{V_t^{-1}}^2\right)
\wedge
\left(c_{2,t}\norm{x_t}_{V_t^{-1}}\right)
\right]
+
\frac{\Delta_t}{2}.
\]
Rearranging gives
\[
\Delta_t
\le
4\left[
\left(c_{1,t}\norm{x_t}_{V_t^{-1}}^2\right)
\wedge
\left(c_{2,t}\norm{x_t}_{V_t^{-1}}\right)
\right].
\]
Since
\[
\left(c_{1,t}\norm{x_t}_{V_t^{-1}}^2\right)
\wedge
\left(c_{2,t}\norm{x_t}_{V_t^{-1}}\right)
\le
c_{2,t}\norm{x_t}_{V_t^{-1}},
\]
we get
\[
\Delta_t
\le
4c_{2,t}\norm{x_t}_{V_t^{-1}}.
\]
Squaring both sides and dividing by \(\Delta_t > 0\) gives
\[
\Delta_t
\le
\frac{
16c_{2,t}^2\norm{x_t}_{V_t^{-1}}^2
}{
\Delta_t
}.
\]
Summing over \(t=1,\dots,T\) proves the claim.
\end{proof}


\begin{proof}[\pfref{cor:EQOL-uniform-contextual-gap-max}]
By \pref{thm:EQOL-contextual-gap-max},
\[
\begin{aligned}
\Reg(T)
&\le
\sum_{t=1}^T
\frac{\overline\beta_t(\delta)^2}{c_{1,t}}
\ind\left\{
0<\Delta_t
\le
\frac{\overline\beta_t(\delta)^2}{c_{1,t}}
\right\} \\
&\quad+
16
\sum_{\substack{1\le t\le T:\\
\Delta_t>\overline\beta_t(\delta)^2/c_{1,t}}}
\frac{c_{2,t}^2\norm{x_t}_{V_t^{-1}}^2}{\Delta_t}.
\end{aligned}
\]
For the first term, if \(\Delta_t>0\), then
\(\Delta_t\ge \Delta_{\min,T}\).  Also
\(\overline\beta_t(\delta)\le \overline\beta_T(\delta)\).  Therefore,
\[
0<\Delta_t
\le
\frac{\overline\beta_t(\delta)^2}{c_{1,t}}
\quad\Longrightarrow\quad
c_{1,t}
\le
\frac{\overline\beta_T(\delta)^2}{\Delta_{\min,T}}.
\]
Thus,
\[
\sum_{t=1}^T
\frac{\overline\beta_t(\delta)^2}{c_{1,t}}
\ind\left\{
0<\Delta_t
\le
\frac{\overline\beta_t(\delta)^2}{c_{1,t}}
\right\}
\le
\overline\beta_T(\delta)^2
\sum_{t=1}^T
\frac{
\ind\left\{
c_{1,t}
\le
\overline\beta_T(\delta)^2/\Delta_{\min,T}
\right\}
}{c_{1,t}}.
\]
For the second term, whenever \(\Delta_t>0\), one has 
\(\Delta_t\ge\Delta_{\min,T}\).  Hence,
\[
16
\sum_{\substack{1\le t\le T:\\
\Delta_t>\overline\beta_t(\delta)^2/c_{1,t}}}
\frac{c_{2,t}^2\norm{x_t}_{V_t^{-1}}^2}{\Delta_t}
\le
\frac{
16(\max_{1 \le t \le T} c_{2, t})^2
}{
\Delta_{\min,T}
}
\sum_{t=1}^T\norm{x_t}_{V_t^{-1}}^2.
\]
Using \pref{lem:elliptical potential},
\[
\sum_{t=1}^T\norm{x_t}_{V_t^{-1}}^2\le \mathsf D_T,
\]
proves the claim.
\end{proof}


\begin{proof}[\pfref{cor:EQOL-minimax-and-uniform-gap}]
Work on the event \(\Ecal_\delta\).
If \(\Delta_{\min,T}=+\infty\), then \(\Reg(T)=0\), so the
conclusion is immediate.  Suppose henceforth that
\(0<\Delta_{\min,T}<+\infty\).
Since \(c_{2,t}=\overline\beta_t(\delta)\),
\pref{thm:EQOL-contextual-gap-max} applies.
Using \(\Delta_t\ge\Delta_{\min,T}\) whenever \(\Delta_t>0\)
and \pref{lem:elliptical potential}, we obtain
\[
\begin{aligned}
\Reg(T)
&\le
\sum_{t=1}^T
\frac{\overline\beta_t(\delta)^2}{c_{1,t}}
\ind\left\{
0<\Delta_t\le\frac{\overline\beta_t(\delta)^2}{c_{1,t}}
\right\}
+\frac{16(\max_{1\le t\le T}c_{2,t})^2\mathsf D_T}
{\Delta_{\min,T}}.
\end{aligned}
\]
We bound the two terms separately.

First, consider the first summation. 
For the minimax schedule,
\[
c_{1,t}
=
\frac{\overline\beta_t(\delta)}{2}
\sqrt{\frac{t}{\mathsf D_t}},
\]
and hence
\[
\frac{\overline\beta_t(\delta)^2}{c_{1,t}}
=
2\overline\beta_t(\delta)\sqrt{\frac{\mathsf D_t}{t}}.
\]
Every round counted in the first sum has
\(\Delta_t\ge\Delta_{\min,T}\), and therefore satisfies
\(c_{1,t}\le\overline\beta_t(\delta)^2/\Delta_{\min,T}\).
This latter condition
\[
c_{1,t}
\le
\frac{\overline\beta_t(\delta)^2}{\Delta_{\min,T}}
\]
implies
\[
\frac{\overline\beta_t(\delta)}{2}
\sqrt{\frac{t}{\mathsf D_t}}
\le
\frac{\overline\beta_t(\delta)^2}{\Delta_{\min,T}},
\]
or equivalently,
\[
t
\le
\frac{
4\overline\beta_t(\delta)^2\mathsf D_t
}{
\Delta_{\min,T}^2
}
\le
\frac{
4\overline\beta_T(\delta)^2\mathsf D_T
}{
\Delta_{\min,T}^2
}.
\]
Thus,
\[
\begin{aligned}
&\sum_{t=1}^T
\frac{\overline\beta_t(\delta)^2}{c_{1,t}}
\ind\left\{
c_{1,t}
\le
\frac{\overline\beta_t(\delta)^2}{\Delta_{\min,T}}
\right\} \\
&\qquad\le
2\overline\beta_T(\delta)\sqrt{\mathsf D_T}
\sum_{1\le t\le 4\overline\beta_T(\delta)^2\mathsf D_T/\Delta_{\min,T}^2}
\frac{1}{\sqrt t}.
\end{aligned}
\]
If the index set is empty, the bound is trivial.  Otherwise, using
\[
\sum_{t=1}^n \frac1{\sqrt t}
\le
2\sqrt n,
\]
we obtain
\[
\begin{aligned}
&\sum_{t=1}^T
\frac{\overline\beta_t(\delta)^2}{c_{1,t}}
\ind\left\{
0<\Delta_t
\le
\frac{\overline\beta_t(\delta)^2}{c_{1,t}}
\right\} \\
&\qquad\le
2\overline\beta_T(\delta)\sqrt{\mathsf D_T}
\cdot
2\sqrt{
\frac{
4\overline\beta_T(\delta)^2\mathsf D_T
}{
\Delta_{\min,T}^2
}
}
=
\frac{
8\overline\beta_T(\delta)^2\mathsf D_T
}{
\Delta_{\min,T}
}.
\end{aligned}
\]

Now consider the second summation.  Since
\(c_{2,t}=\overline\beta_t(\delta)\le \overline\beta_T(\delta)\),
\[
\begin{aligned}
\frac{
16(\max_{1\le t\le T}c_{2,t})^2
}{
\Delta_{\min,T}
}
\mathsf D_T
&\le
\frac{
16\overline\beta_T(\delta)^2\mathsf D_T
}{
\Delta_{\min,T}
}.
\end{aligned}
\]

Combining the two bounds gives
\[
\Reg(T)
\le
\frac{
8\overline\beta_T(\delta)^2\mathsf D_T
}{
\Delta_{\min,T}
}
+
\frac{
16\overline\beta_T(\delta)^2\mathsf D_T
}{
\Delta_{\min,T}
}
=
\frac{
24\overline\beta_T(\delta)^2\mathsf D_T
}{
\Delta_{\min,T}
}.
\]
The simultaneous minimax bound follows from \pref{cor:EQOL-gap-independent},
which holds on the same confidence event.  Finally, for fixed
\(L,S,R,\lambda\) and fixed \(\delta\),
\[
\overline\beta_T(\delta)^2=\widetilde{\mathcal{O}}(d),
\qquad
\mathsf D_T=\widetilde{\mathcal{O}}(d),
\]
and therefore
\[
\overline\beta_T(\delta)^2\mathsf D_T
=
\widetilde{\mathcal{O}}(d^2).
\]
This proves the claimed
\[
\Reg(T)
=
\widetilde{\mathcal{O}}(d\sqrt T)
\wedge
\widetilde{\mathcal{O}}\!\left(\frac{d^2}{\Delta_{\min,T}}\right).
\]
\end{proof}

\subsection{\pfref{thm:EQOL-gap-lower}}
\label{app:proof of EQOL-gap-lower}

The proof of the lower bound uses
\(\exp(\Theta(d))\) actions with fixed features, which form a subclass of
our time-varying contextual model.  Thus the lower bound also applies to
that model; it does not require context variation.
To compare with the high-probability upper bound, take
\(\delta=(T+1)^{-2}\) in \pref{cor:EQOL-minimax-and-uniform-gap}.
Under the normalization \(L=S=R=\lambda=1\), the deterministic bound
\(\Reg(T)\le2T\) limits the failure-event contribution to
\(2T/(T+1)^2\).

We first bound the probability of identifying a parameter from adaptive
Gaussian observations when the sampling rule has no access to the hidden
parameter index and is therefore the same under all parameters.

\begin{lemma}[Adaptive Gaussian decoding]
\label{lem:EQOL-gaussian-decoding}
Let \(I\) be uniform on \(\{1,\ldots,M\}\), where \(M\ge2\), and let
\(\theta_1,\ldots,\theta_M\in\RR^d\) satisfy
\(\norm{\theta_i}_2\le A\) for some \(A>0\).
At each step \(s\), an adaptive algorithm selects \(X_s\) using past
observations and internal randomness independent of \(I\), and observes
\(Y_s=X_s^\top\theta_I+\eta_s\), where the \(\eta_s\) are independent
standard Gaussian variables, independent of \(I\) and the algorithm's
randomness.  Suppose that \(\sum_{s=1}^n\norm{X_s}_2^2\le E\) pathwise
for some deterministic \(E\ge0\).  Any possibly randomized estimate
\(\widehat I\) based on this transcript satisfies
\[
\PP(\widehat I=I)\le \frac{\exp(A\sqrt E)}{M}.
\]
The statement also holds for \(n=0\), with \(E=0\).
\end{lemma}

\begin{proof}
If \(E=0\), all observations and the algorithm's randomness are independent of
\(I\), giving success probability \(1/M\).
Assume \(E>0\).
Denote the algorithm's random seed by $\xi$ and let $(\xi, X_1, Y_1, \ldots, X_n, Y_n)$ be the history.
The parameter $\theta$ and the algorithm define a probability distribution over the history, which we denote by $P_{\theta}$.
Consequently, \(P_0\) is the probability distribution under parameter zero ($\theta = 0$) and the same algorithm.
For
\[
S_n:=\sum_{s=1}^nX_sY_s,
\qquad
G_n:=\sum_{s=1}^nX_sX_s^\top,
\]
the likelihood ratio under any parameter \(\theta\in\RR^d\) is
\[
L_\theta
:=\frac{dP_\theta}{dP_0}
=\exp\left(\theta^\top S_n-\frac12\theta^\top G_n\theta\right).
\]
The adaptive sampling rule is common to all parameters and therefore
cancels in this likelihood ratio.
For \(v>0\), integrate against the Gaussian measure
\(\nu_v=\mathcal N(0,vI_d)\):
\[
\Lambda_v:=\int L_u\,\nu_v(du)
=\det(I_d+vG_n)^{-1/2}
\exp\left(\frac12 S_n^\top(G_n+v^{-1}I_d)^{-1}S_n\right).
\]
Since each \(L_u\) is a likelihood ratio, \(\EE_0[\Lambda_v] = \int \EE_{0}[ L_u]\, \nu_v(du) = \int \EE_{u}[1]\, \nu_v(du)=1\).
Completing the square, or using
\(\theta^\top S_n-\tfrac12S_n^\top B^{-1}S_n
\le\tfrac12\theta^\top B\theta\) with
\(B=G_n+v^{-1}I_d\), yields
\begin{align*}
\log\frac{L_{\theta_i}}{\Lambda_v}
&\le \frac{\norm{\theta_i}_2^2}{2v}
     +\frac12\log\det(I_d+vG_n)\\
&\le \frac{A^2}{2v}+\frac v2\operatorname{tr}(G_n)
 \le \frac{A^2}{2v}+\frac{vE}{2}.
\end{align*}
Taking \(v=A/\sqrt E\) gives
\(L_{\theta_i}\le\exp(A\sqrt E)\Lambda_v\) pointwise.
Let \(q_i\) denote the conditional probability that $\widehat{I} = i$ given the history, so that \(\sum_{i=1}^M q_i=1\).  Then
\[
\PP(\widehat I=I)
= \frac{1}{M}\sum_{i=1}^M \EE_{\theta_i} [q_i]
=\frac1M\sum_{i=1}^M\EE_0[q_iL_{\theta_i}]
\le\frac{\exp(A\sqrt E)}{M}
\EE_0\left[\Lambda_v\sum_{i=1}^M q_i\right]
=\frac{\exp(A\sqrt E)}{M}.
\]
The Gaussian mixing measure \(\nu_v\) is used only for comparison and need not be supported
on the original parameter family.
\end{proof}

\begin{proof}[\pfref{thm:EQOL-gap-lower}]
\textit{Set selection.}
We begin by choosing a finite set of vectors $\{v_1, \ldots, v_M\} \subset \{ -\frac{1}{\sqrt{d}}, + \frac{1}{\sqrt{d}} \}^d$ such that the Hamming distance between any two distinct vectors in the set is at least $\lfloor d/4 \rfloor + 1$.
The Gilbert--Varshamov bound~\citep{gilbert1952comparison} guarantees that one can construct such a set with $M \ge e^{\kappa d}$, where $\kappa := \log 2 - h(1/4) > 0$ is a universal constant and $h(p):=-p\log p - (1 - p) \log(1 - p)$.
Consequently, we have
\[
\norm{v_i}_2=1,
\qquad v_i^\top v_j<\frac12\quad(i\ne j),
\qquad
e^{\kappa d}\le M\le2^d.
\]
Note that $\kappa > 0$ implies $M \ge 2$.

\medskip
\noindent\textit{Instances with an exact prescribed gap.}
Fix \(g\in[\Delta,1/4]\), to be chosen below, and define
\[
r:=1-\frac{\Delta}{2g}\in[1/2,1),
\qquad
\Xcal:=\{v_j,rv_j:1\le j\le M\},
\qquad
\theta_i:=2gv_i.
\]
This action set is shared by all parameters and is fixed over time.
Its \(2M\le2^{d+1}\) actions have norm at most one, and
\(\norm{\theta_i}_2=2g\le1/2\).
Under \(\theta_i\), the action \(v_i\) has mean reward \(2g\), while
\(rv_i\) has mean reward \(2g-\Delta\).
For \(j\ne i\) and \(a\in\{1,r\}\),
\(\langle av_j,\theta_i\rangle=2ga\,v_j^\top v_i\le g\).
Thus every action with index \(j\ne i\) has gap at least \(g\ge\Delta\).
The optimal action is uniquely \(v_i\), and the minimum positive gap is
exactly \(\Delta\) for every parameter in
\(\Theta:=\{\theta_1,\ldots,\theta_M\}\).

\medskip
\noindent\textit{Regret before identifying the index.}
Fix any algorithm and draw \(I\) uniformly from
\(\{1,\ldots,M\}\).  Let \(\widehat I_t=j\) if the selected action at
round \(t\) is \(v_j\) or \(rv_j\).
This is an estimator based on the first \(t-1\) observations and the
algorithm's randomness, as in \pref{lem:EQOL-gaussian-decoding}.  Since \(\norm{\theta_I}_2=2g\) and
\(\sum_{s<t}\norm{X_s}_2^2\le t-1\),
\pref{lem:EQOL-gaussian-decoding} implies
\[
\PP(\widehat I_t=I)
\le \frac{\exp(2g\sqrt{t-1})}{M}.
\]
Set
\[
N:=1+\left\lfloor\frac{(\log M)^2}{16g^2}\right\rfloor.
\]
For every \(t\le N\), the success probability is at most
\(M^{-1/2}\le2^{-1/2}\).  A wrong index incurs regret at least \(g\),
so nonnegativity of all other regret terms gives
\begin{align}
\frac1M\sum_{i=1}^M\EE_{\theta_i}[\Reg(T)]
&\ge(1-2^{-1/2})g\min\{T,N\}\nonumber\\
&\ge c_0\min\left\{Tg,\frac{d^2}{g}\right\},
\label{eq:EQOL-gap-lower-scale}
\end{align}
where \(c_0:=(1-2^{-1/2})\kappa^2/16>0\).
Here we used \(N\ge(\log M)^2/(16g^2)\ge\kappa^2d^2/(16g^2)\)
and \(\kappa^2/16<1\).  The additional one in the definition of \(N\)
ensures that this argument also covers short horizons and small dimensions.

\medskip
\noindent\textit{Choice of scale.}
Choose
\[
g:=\max\left\{\Delta,\min\left\{\frac14,\frac d{\sqrt T}\right\}\right\}.
\]
Since \(\Delta\le1/4\), direct evaluation gives
\[
\min\left\{Tg,\frac{d^2}{g}\right\}
=
\begin{cases}
T/4, & T\le16d^2,\\
d\sqrt T, & 16d^2\le T\le d^2/\Delta^2,\\
d^2/\Delta, & T\ge d^2/\Delta^2.
\end{cases}
\]
In each case this is at least
\(\tfrac14\min\{T,d\sqrt T,d^2/\Delta\}\).
The maximum over parameters is at least the uniform average in
\eqref{eq:EQOL-gap-lower-scale}, proving the theorem with \(c=c_0/4\).
The construction may depend on \(d,T,\Delta\), but its action set is
identical under every parameter and constant over all rounds.
\end{proof}

\subsection{\pfref{thm:EQOL-cap-necessity}}
\label{app:proof of EQOL-cap-necessity}

\begin{proof}[\pfref{thm:EQOL-cap-necessity}]
Consider the noiseless instance
\[
\theta_*=-\Delta\sum_{j=1}^d e_j .
\]
Then
\[
\norm{\theta_*}_2=\Delta\sqrt d\le S.
\]
At every round, let
\[
\Xcal_t=\{0,e_1,\dots,e_d\}.
\]
The optimal action is \(0\), with reward \(0\).  Every action \(e_j\) has
reward \(-\Delta\), so every pull of any \(e_j\) incurs regret \(\Delta\).  Thus
the instance has uniform positive gap \(\Delta\).

Let \(N_j(t-1)\) be the number of times action \(e_j\) has been selected before
round \(t\).  Since the rewards are noiseless and \(\lambda=1\), the ridge
estimate satisfies
\[
\widehat\theta_{t,j}
=
-\frac{N_j(t-1)\Delta}{1+N_j(t-1)}.
\]
Moreover,
\[
\norm{e_j}_{V_t^{-1}}^2
=
\frac{1}{1+N_j(t-1)}.
\]
Therefore, the \EQOL index of \(e_j\) at round \(t\) is
\[
-\frac{N_j(t-1)\Delta}{1+N_j(t-1)}
+
\left(
\frac{c_{1,t}}{1+N_j(t-1)}
\right)
\wedge
\left(
\frac{c_{2,t}}{\sqrt{1+N_j(t-1)}}
\right),
\]
while the index of the optimal action \(0\) is exactly \(0\).

Now consider any round \(t\ge \lfloor T/2\rfloor\).  Since the schedules are
nondecreasing,
\[
c_{1,t}\ge c_{1,\lfloor T/2\rfloor},
\qquad
c_{2,t}\ge c_{2,\lfloor T/2\rfloor}.
\]
Suppose \(N_j(t-1)<m\).  By the definition of \(m\),
\[
N_j(t-1)
<
\frac{c_{1,\lfloor T/2\rfloor}}{2\Delta},
\]
and hence
\[
c_{1,t}
>
N_j(t-1)\Delta.
\]
Thus,
\[
\frac{c_{1,t}}{1+N_j(t-1)}
>
\frac{N_j(t-1)\Delta}{1+N_j(t-1)}.
\]
Similarly,
\[
N_j(t-1)
<
\frac{c_{2,\lfloor T/2\rfloor}^2}{16\Delta^2}
\]
implies
\[
c_{2,t}
\ge c_{2,\lfloor T/2\rfloor}
>
4\Delta\sqrt{N_j(t-1)}.
\]
Therefore,
\[
\frac{c_{2,t}}{\sqrt{1+N_j(t-1)}}
>
\frac{N_j(t-1)\Delta}{1+N_j(t-1)}.
\]
Both branches of the bonus exceed the magnitude of the negative estimated
mean, so the index of \(e_j\) is strictly positive.

Hence, after time \(\lfloor T/2\rfloor\), as long as there exists a coordinate
\(j\) with \(N_j(t-1)<m\), \EQOL selects a suboptimal action \(e_j\), because
some suboptimal action has positive index while the optimal action \(0\) has
index \(0\).

Suppose, for contradiction, that \(\sum_{j=1}^dN_j(T)<dm\).
Then, before every round \(t\ge\lfloor T/2\rfloor\), some
coordinate has fewer than \(m\) observations.  Thus every such
round selects a suboptimal action, implying
\[
\sum_{j=1}^dN_j(T)
\ge T-\lfloor T/2\rfloor+1
>\frac T4\ge dm,
\]
a contradiction.  Hence \(\sum_{j=1}^dN_j(T)\ge dm\).
Each such pull incurs regret \(\Delta\), so
\[
\Reg(T)\ge d\Delta m.
\]
The final display follows by substituting the definition of \(m\) and absorbing
constants.
\end{proof}

\subsection{\pfref{lem:quasi-compensation}}
\label{app:proof of quasi-compensation}

\begin{proof}[\pfref{lem:quasi-compensation}]
Under \(\Ecal_\delta\),
\[
    |x^\top(\widehat\theta_t-\theta_*)|
    \le
\norm{\widehat\theta_t-\theta_*}_{V_t} \norm{x}_{V_t^{-1}}
    \le
    \beta_t(\delta)\norm{x}_{V_t^{-1}}
    \qquad
    \forall t\ge1,
    \forall x\in\RR^d .
\]
Therefore, it suffices to show
\[
\beta_t(\delta)\norm{x}_{V_t^{-1}}
\le
\left(c_{1,t}\norm{x}_{V_t^{-1}}^2\right)
\wedge
\left(c_{2,t}\norm{x}_{V_t^{-1}}\right)
+
\frac{\beta_t(\delta)^2}{4c_{1,t}}
\vee
\left[\left(\beta_t(\delta)-c_{2,t}\right)_+
\norm{x}_{V_t^{-1}}
\right].
\]

(i) Suppose first that
\[
c_{1,t}\norm{x}_{V_t^{-1}}^2
\le
c_{2,t}\norm{x}_{V_t^{-1}} .
\]
Then
\[
\left(c_{1,t}\norm{x}_{V_t^{-1}}^2\right)
\wedge
\left(c_{2,t}\norm{x}_{V_t^{-1}}\right)
=
c_{1,t}\norm{x}_{V_t^{-1}}^2 .
\]
By Young's inequality,
\[
\beta_t(\delta)\norm{x}_{V_t^{-1}}
\le
c_{1,t}\norm{x}_{V_t^{-1}}^2
+
\frac{\beta_t(\delta)^2}{4c_{1,t}} .
\]
Hence,
\begin{equation}\label{eq:sharper_squared_bonus_case}
\beta_t(\delta)\norm{x}_{V_t^{-1}}
\le
\left(c_{1,t}\norm{x}_{V_t^{-1}}^2\right)
\wedge
\left(c_{2,t}\norm{x}_{V_t^{-1}}\right)
+
\frac{\beta_t(\delta)^2}{4c_{1,t}}.    
\end{equation}

(ii) Now suppose that
\[
c_{1,t}\norm{x}_{V_t^{-1}}^2
>
c_{2,t}\norm{x}_{V_t^{-1}} .
\]
Then
\[
\left(c_{1,t}\norm{x}_{V_t^{-1}}^2\right)
\wedge
\left(c_{2,t}\norm{x}_{V_t^{-1}}\right)
=
c_{2,t}\norm{x}_{V_t^{-1}} ,
\]
%
which yields
\begin{align}
\beta_t(\delta)\norm{x}_{V_t^{-1}} 
& =
c_{2,t}\norm{x}_{V_t^{-1}}
+
\left(\beta_t(\delta)-c_{2,t}\right)
\norm{x}_{V_t^{-1}} \notag\\
& \le \left(c_{1,t}\norm{x}_{V_t^{-1}}^2\right)
\wedge
\left(c_{2,t}\norm{x}_{V_t^{-1}}\right)
+
\left(\beta_t(\delta)-c_{2,t}\right)_+
\norm{x}_{V_t^{-1}}.
\label{eq:sharper_linear_bonus_case}
\end{align}

Hence, the desired bound also holds in this case.

Thus, in all cases, combining Eq.\eqref{eq:sharper_squared_bonus_case} and Eq.\eqref{eq:sharper_linear_bonus_case} yields
\[
\beta_t(\delta)\norm{x}_{V_t^{-1}}
\le
\left(c_{1,t}\norm{x}_{V_t^{-1}}^2\right)
\wedge
\left(c_{2,t}\norm{x}_{V_t^{-1}}\right)
+
\frac{\beta_t(\delta)^2}{4c_{1,t}}
\vee
\left[ \left(\beta_t(\delta)-c_{2,t}\right)_+
\norm{x}_{V_t^{-1}}
\right].
\]
\end{proof}

\section{Tail Risk of \EQOL}

This section derives explicit worst-case and uniform-gap tail bounds for
\EQOL from the quasi-optimism analysis.  
These bounds quantify the
dependence of the regret tail on the exploration schedule and connect
our framework to the expectation--tail tradeoffs studied by~\citet{simchi2023regret,simchi2025simple}.

\begin{theorem}
Assume \(\lambda=L=1\), \(S=\sqrt d\), \(R>0\), and
\(0\le\Delta_t\le1\) almost surely for every \(t\).
Run \EQOL with
\[
c_{1,t}=\sqrt{\frac{dt}{\mathsf D_t}},
\qquad
\mathsf D_t=2d\log(1+t/d),
\]
and a deterministic, nondecreasing sequence
\(\{c_{2,t}\}_{t\ge1}\subset(0,\infty]\).
For every integer \(T\ge1\) and every real \(x\) with
\(2\le x\le T\), let \(m=\lfloor x/2\rfloor\).  Then:

\textnormal{\bf (Gap-independent tail)}
\[
\PP\bigl(\Reg(T)\ge x\bigr)
\le
1\wedge
\left\{
\left(1+\frac Td\right)^{d/2}
\exp\!\left[
\frac d{R^2}
-\left(
\frac{x}{8R^2\sqrt{2T\log(1+T)}}
\wedge
\frac{c_{2,m}^2}{4R^2}
\right)
\right]
\right\}.
\]

\textnormal{\bf (Uniform-gap-dependent tail)}
Suppose additionally that, for some deterministic \(\Delta>0\),
almost surely every positive contextual gap in rounds \(1,\ldots,T\)
is at least \(\Delta\).  Then
\[
\PP\bigl(\Reg(T)\ge x\bigr)
\le
1\wedge
\left\{
\left(1+\frac Td\right)^{\!d/2}
\!\!\!\exp\!\left[
\frac d{2R^2}
\!-\!\left(
\frac{1}{4R^2}
\sqrt{\left(
\frac{x\Delta}{8\log(1\!+\!T)}-8dc_{2,T}^2
\right)_{\!\!+}}
\!\wedge
\frac{c_{2,m}^2}{4R^2}
\right)
\right]
\right\}.
\]
The uniform positive gap assumption is vacuous on realizations with no positive
contextual gaps, on which \(\Reg(T)=0\).
When \(c_{2,T}=+\infty\), the right-hand side is interpreted as
\(1\), consistently with \((a-\infty)_+=0\).

For the remaining thresholds, the trivial bounds are
\(\PP(\Reg(T)\ge x)\le1\) when \(0<x<2\), and
\(\PP(\Reg(T)\ge x)=0\) when \(x>T\).
\end{theorem}

\begin{proof}
Fix \(T\) and \(x\in[2,T]\), and write
\[
D=\mathsf D_T,
\qquad h=d\log(1+T/d),
\qquad b_\delta=\overline\beta_T(\delta).
\]
On the global concentration event \(\Ecal_\delta\), which has
probability at least \(1-\delta\),
\(\beta_t(\delta)\le b_\delta\) for every \(t\le T\), and
\[
b_\delta^2
\le 2d+2R^2h+4R^2\log(1/\delta).
\]
In particular, if
\[
\delta>
\exp\!\left(
\frac h2+\frac d{2R^2}-\frac{c_{2,m}^2}{4R^2}
\right),
\tag{$\ast$}
\]
then \(b_\delta<c_{2,m}\le c_{2,t}\) for every \(t>m\).
The first \(m\) rounds contribute at most \(m\le x/2\).
All subsequent bounds are applied to the original trajectory on
\(\Ecal_\delta\); the algorithm is not restarted.

For the gap-independent bound, under \((\ast)\),
\pref{lem:onestep-EQOL-max} and the elliptical-potential lemma give
\[
\begin{aligned}
\Reg(T)
&\le \frac x2
  +2c_{1,T}D
  +\frac{b_\delta^2}{2}\sum_{t=m+1}^T\frac1{c_{1,t}}\\
&\le \frac x2
  +2\sqrt{dDT}
  +b_\delta^2\sqrt{\frac{DT}{d}}\\
&\le \frac x2
  +4\sqrt{dDT}
  +2R^2\sqrt{\frac{DT}{d}}
     \bigl(h+2\log(1/\delta)\bigr).
\end{aligned}
\]
Here \(c_{1,t}\) is nondecreasing because
\(t/\log(1+t/d)\) is increasing, and
\[
\sum_{t=1}^T\frac1{c_{1,t}}
\le \sqrt{\frac Dd}\sum_{t=1}^Tt^{-1/2}
\le 2\sqrt{\frac{DT}{d}}.
\]
Define
\[
q_1=
\exp\!\left[
\frac h2+\frac d{R^2}
-\left(
\frac{\sqrt d\,x}{8R^2\sqrt{DT}}
\wedge\frac{c_{2,m}^2}{4R^2}
\right)
\right].
\]
If \(q_1<1\), every \(\delta\in(q_1,1)\) satisfies \((\ast)\)
and makes the last regret bound strictly smaller than \(x\).
Thus \(\PP(\Reg(T)\ge x)\le\delta\); letting
\(\delta\downarrow q_1\) proves
\(\PP(\Reg(T)\ge x)\le1\wedge q_1\).
The same conclusion is trivial when \(q_1\ge1\).

For the gap-dependent bound, the case \(c_{2,T}=+\infty\) is trivial,
so assume \(c_{2,T}<\infty\).  Work also on the probability-one event
in the uniform positive gap assumption.  Under \((\ast)\), apply the one-step
argument in the proof of \pref{thm:EQOL-contextual-gap-max}
only to rounds \(t>m\), using \(b_\delta\) as a common confidence
radius.  Rounds with \(\Delta_t=0\) contribute nothing.
For a positive-gap round with \(\Delta_t\le b_\delta^2/c_{1,t}\),
we have \(c_{1,t}\le b_\delta^2/\Delta\) and can bound its regret
by \(b_\delta^2/c_{1,t}\).  Otherwise, the one-step bound implies
\(\Delta_t\le4c_{2,t}\|x_t\|_{V_t^{-1}}\), and hence
\[
\Delta_t\le
\frac{16c_{2,t}^2\|x_t\|_{V_t^{-1}}^2}{\Delta_t}
\le
\frac{16c_{2,T}^2\|x_t\|_{V_t^{-1}}^2}{\Delta}.
\]
Consequently,
\[
\begin{aligned}
\Reg(T)
&\le \frac x2
 +b_\delta^2\sum_{t=1}^T
   \frac{\ind\{c_{1,t}\le b_\delta^2/\Delta\}}{c_{1,t}}
 +\frac{16c_{2,T}^2D}{\Delta}\\
&\le \frac x2
 +\frac{2b_\delta^4D}{d\Delta}
 +\frac{16c_{2,T}^2D}{\Delta}.
\end{aligned}
\]
Indeed, \(c_{1,t}\le b_\delta^2/\Delta\) implies
\(t\le b_\delta^4D/(d\Delta^2)\); combining this with
\(1/c_{1,t}\le\sqrt{D/(dt)}\) and
\(\sum_{t=1}^nt^{-1/2}\le2\sqrt n\) proves the second inequality.

Set
\[
Q=\left(\frac{dx\Delta}{4D}-8dc_{2,T}^2\right)_+,
\qquad
q_2=
\exp\!\left[
\frac h2+\frac d{2R^2}
-\left(
\frac{\sqrt Q}{4R^2}
\wedge\frac{c_{2,m}^2}{4R^2}
\right)
\right].
\]
If \(q_2<1\), then \(Q>0\), and every
\(\delta\in(q_2,1)\) satisfies \((\ast)\) and
\(b_\delta^2<\sqrt Q\).
The preceding regret bound is therefore strictly smaller than
\[
\frac x2+\frac{2QD}{d\Delta}
+\frac{16c_{2,T}^2D}{\Delta}=x.
\]
Letting \(\delta\downarrow q_2\), and using the trivial probability
bound when \(q_2\ge1\), gives
\(\PP(\Reg(T)\ge x)\le1\wedge q_2\).

Finally,
\(\exp(h/2)=(1+T/d)^{d/2}\) and
\(D/d=2\log(1+T/d)\le2\log(1+T)\).
Substituting this last upper bound for \(D/d\) in \(q_1\) and
\(q_2\) can only increase their values, yielding the two displayed
bounds.  The remaining threshold cases follow from
\(0\le\Reg(T)\le T\).
\end{proof}

\section{Auxiliary Lemmas}

\begin{lemma}[Determinant-trace inequality, Lemma 10 in \citet{abbasi2011improved}]
\label{lem:determinant trace inequality}
Suppose $x_1, x_2, \dots, x_t \in \mathbb{R}^d$ with $\|x_s\|_2 \le L$ for all $1 \le s \le t$. Let $V_t = \lambda I + \sum_{s=1}^{t-1} x_s x_s^\top$ for some $\lambda > 0$. Then, $\det(V_t) \le (\lambda + tL^2/d)^d$.
\end{lemma}

\begin{lemma}[Elliptical potential lemma]
\label{lem:elliptical potential}
    Suppose $x_1, x_2, \dots, x_t \in \mathbb{R}^d$ with $\|x_s\|_2 \le L$ for all $1 \le s \le t$.
    Let $V_t = \lambda I + \sum_{s=1}^{t-1} x_s x_s^\top$ for some $\lambda > 0$.
    Then, it holds that
    \begin{align*}
        \sum_{s=1}^t \| x_s \|_{V_s^{-1}}^2 \le \mathsf D_t
:=
d \left(1+\frac{L^2}{\lambda}\right)
\log\left(1+\frac{tL^2}{\lambda d}\right)
        \, .
    \end{align*}
\end{lemma}

\begin{proof}
    From \(\| x_s \|_{V_s^{-1}}^2 \le \frac{L^2}{\lambda}\), it holds that \(\| x_s \|_{V_s^{-1}}^2 \le \big( 1 + \frac{L^2}{\lambda} \big) \log \big(1 + \| x_s \|_{V_s^{-1}}^2\big)\).
    The rest of the proof is identical to the proof of Lemma 11 in \citet{abbasi2011improved}.
\end{proof}

\section{Experimental Details and Additional Experiments}
\label{app:experiment}

\subsection{Experimental details of the experiments in the main text}
\label{app:experiment-details}

\paragraph{Evaluation protocol.}
All reported reruns use fixed algorithm definitions and coefficient rules,
with no performance-based hyperparameter search, empirical exploration
multipliers, seed selection, or replacement of unfavorable replications.
Each \((K,d)\) configuration has \(20\) independent replications, and every
replication is retained. Within a replication, methods share the environment,
candidate sets, user sequence where applicable, and exogenous reward-noise
sequence; randomized algorithms have separate random streams.
The master seed is fixed (20261106), with separate streams indexed by benchmark,
\(K\), \(d\), replication, and method.
Initial exploration, if there is any, are included in the horizon and regret.

\paragraph{Performance measure.}
Let \(\mu_t(x)\) be the conditional mean reward on the reporting scale.
For method \(A\), we record
\[
    \Reg_A(t)=\sum_{s=1}^{t}
       \left\{\max_{x\in\Xcal_s}\mu_s(x)-\mu_s(x_s^A)\right\}.
\]
For synthetic experiments, \(\mu_t(x)=x^\top\theta_*\); for MovieLens, the feedback
is the reconstructed, clipped rating defined in the paragraph \textbf{MovieLens benchmark} below.
At every round, the center curve in each plot is the mean across replications and the
shade for each curve is plus or minus one sample standard deviation.

\paragraph{Synthetic fixed-arm benchmark.}
For each replication, sample \(x_i\overset{\mathrm{i.i.d.}}\sim\Ncal(0,I_d)\),
\(i=1,\ldots,K\), and set \(\Xcal_t=\{x_1,\ldots,x_K\}\) for all
\(t\le T=1000\). The arms are not normalized.
Independently sample \(g\sim\Ncal(0,I_d)\) and set
\(\theta_*=g/\|g\|_2\). The observed reward is
\[
    y_t=x_t^\top\theta_*+\eta_t,
    \qquad \eta_t\overset{\mathrm{i.i.d.}}\sim\Ncal(0,1).
\]
We vary \(K\in\{20,40,80,160\}\) and \(d\in\{10,20,30,40\}\).
For coefficients requiring a feature bound, use the realized
\(L=\max_i\|x_i\|_2\); the lower norm bound used by \QGLOC is
\(r_{\min}=\min_i\|x_i\|_2\).
These quantities depend only on the observed arm features, not on rewards.

\paragraph{MovieLens benchmark.}
MovieLens 100K~\citep{harper2015movielens} contains \(100{,}000\) ratings
from \(943\) users on \(1682\) movies, on the scale \(1\)--\(5\).
In the user--movie matrix, retain observed ratings and fill each missing
entry with the average of that user's observed-rating mean and that
movie's observed-rating mean. Let \(M\) be the filled matrix and
\(\bar M\) its grand mean. From the rank-\(r\) SVD of the centered matrix,
\[
    M-\bar M\mathbf{1}\mathbf{1}^\top
       \approx U_r\Sigma_r W_r^\top,
    \qquad
    a_j=(U_r\Sigma_r^{1/2})_{j,:}^\top,\quad
    v_i=(W_r\Sigma_r^{1/2})_{i,:}^\top,
\]
construct \(x_{j,i}=a_j\otimes v_i\), equivalently the row-wise
vectorization of \(a_jv_i^\top\). The embedding ranks
\(r\in\{5,6,7,8\}\) give \(d=r^2\in\{25,36,49,64\}\).
Define the rating-scale mean and the algorithm-update reward by
\[
    q_{j,i}=\operatorname{clip}_{[1,5]}(\bar M+a_j^\top v_i),
    \qquad y_{j,i}=\frac{q_{j,i}-1}{4}.
\]
Each replication samples a fixed candidate movie set \(\mathcal I\)
uniformly without replacement, with
\(K\in\{200,500,1000,1500\}\).
At round \(t\le T=2000\), sample \(j_t\) independently and uniformly from
the \(943\) users, reveal
\(\Xcal_t=\{x_{j_t,i}:i\in\mathcal I\}\), and return
\(y_{j_t,i_t}\) for the selected movie. No additional reward noise is added.
Thus the feedback is a reconstructed rating, not a sampled held-out rating,
and no random ground-truth parameter is introduced in this benchmark.
Regret is measured as
\[
    \Reg_A(t)=\sum_{s=1}^{t}
       \left(\max_{i\in\mathcal I}q_{j_s,i}-q_{j_s,i_s^A}\right).
\]
The norm bounds are computed over all users and the selected movies:
\[
    L=\max_j\|a_j\|_2\max_{i\in\mathcal I}\|v_i\|_2,
    \qquad
    r_{\min}=\min_j\|a_j\|_2\min_{i\in\mathcal I}\|v_i\|_2.
\]
The offset, normalization, and clipping mean that these rewards need not be
linear in the supplied features. MovieLens is therefore a real-data-derived
semisynthetic robustness benchmark, not a test of exact linear realizability.

\paragraph{Shared inputs and notation.}
The common inputs are \(R=1\), \(S=1\), and \(\delta=0.05\).
For \LinUCB, \LinTS, \QGLOC, \UCBL, and \EQOL, set \(\lambda=1\).
\LinPHE instead uses the initialization-dependent regularizer below.
For the synthetic benchmarks, \(R=1\) and \(S=1\) are valid noise and
parameter bounds. For MovieLens, \(R=1\) is a conservative bound on the
zero observation noise, while \(S=1\) is only a common nominal input:
it does not certify a realizable linear parameter or absorb misspecification.
The numerical choices \(\lambda=1\) and \(\delta=0.05\) are fixed experimental
conventions, not uniquely prescribed constants in all the source papers.
Each method maintains its own history. Using pre-action indexing, write
\[
    V_t=\lambda I_d+\sum_{s<t}x_sx_s^\top,
    \qquad \widehat\theta_t=V_t^{-1}\sum_{s<t}x_sy_s,
    \qquad z_t(x)=x^\top V_t^{-1}x.
\]
The following definitions specify the exact implemented rules; method-specific
histories are implicit. All candidate maximizations are exact, with a common
first-maximizer tie-breaking convention.

\paragraph{\LinUCB.}
We use the self-normalized confidence
radius of \citet[Theorem~2]{abbasi2011improved}:
\[
    \beta_t^{\mathrm{UCB}}
      =\sqrt{\lambda}S+
       R\sqrt{\log\!\frac{\det(V_t)}{\lambda^d}+2\log(1/\delta)},
    \qquad
    b_t^{\mathrm{UCB}}(x)=\beta_t^{\mathrm{UCB}}\sqrt{z_t(x)}.
\]
The action maximizes \(x^\top\widehat\theta_t+b_t^{\mathrm{UCB}}(x)\).
This is the \OFUL-style confidence index, labeled \LinUCB throughout the
experiments; it is not a separate disjoint model for each arm.
To be consistent with its theoretical guarantee, no empirical shrinkage of the radius is used.

\paragraph{\LinTS.}
We use the frequentist sampling rule of \citet{abeille2017linear},
with their deterministic confidence envelope expressed for feature bound
\(L\) instead of the unit-feature normalization:
\[
    \delta_{\mathrm{TS}}=\frac{\delta}{4T},\qquad
    \beta_t^{\mathrm{TS}}
      =\sqrt{\lambda}S+
       R\sqrt{d\log\!\left(1+\frac{tL^2}{\lambda}\right)
                    +2\log(1/\delta_{\mathrm{TS}})},
\]
\[
    \widetilde\theta_t=\widehat\theta_t+
       \beta_t^{\mathrm{TS}}V_t^{-1/2}\xi_t,
    \qquad \xi_t\sim\Ncal(0,I_d),\qquad
    x_t\in\arg\max_{x\in\Xcal_t}x^\top\widetilde\theta_t.
\]
There is no empirical reduction of
the sampling scale, consistent with its theoretical guarantee.

\paragraph{\LinPHE: an explicitly adapted implementation.}
The original \LinPHE analysis~\citep[Theorem~4 and Table~1]{kveton2020perturbed}
uses bounded rewards, an intercept, and a fixed spanning action set.
Our Gaussian rewards, possibly rank-deficient fixed arms, and changing
contexts do not jointly satisfy these assumptions.
We therefore report a centered, sub-Gaussian, rank-aware extension, not
the original theorem verbatim.
For fixed arms, let \(P\) be an orthonormal basis for their span; for changing
contexts use \(P=I_d\). Write \(u_s=P^\top x_s\) and \(p=\dim(u_s)\).
Initialization selects the available arm with the largest squared residual
outside the span of previous features until that span has dimension \(p\).
If this occurs after \(\tau\) rounds, set
\[
    H=\sum_{s=1}^{\tau}u_su_s^\top,\qquad
    \lambda_{\mathrm P}=\frac{\lambda_{\min}(H)}{3},
\]
\[
    c_{\mathrm P}
      =R\sqrt{p\log\!\left(T+\frac{T^2L^2}{p\lambda_{\mathrm P}}\right)}
         +\sqrt{\lambda_{\mathrm P}}S,
    \qquad
    a=\left\lceil16\left(\frac{c_{\mathrm P}}{2R}\right)^2\right\rceil.
\]
At every subsequent round, independently redraw
\(B_{s,t}\sim\operatorname{Binomial}(a,1/2)\) for all \(s<t\), and use
\[
    \zeta_{s,t}=2R(B_{s,t}-a/2),\qquad
    \widetilde\theta_t^{\mathrm P}
      =P\left(\lambda_{\mathrm P}I_p+\sum_{s<t}u_su_s^\top\right)^{-1}
           \sum_{s<t}u_s(y_s+\zeta_{s,t}).
\]
The action maximizes \(x^\top\widetilde\theta_t^{\mathrm P}\).
The factor \(16\) follows the source count rule after pseudo-reward amplitude
normalization, but centering and the concentration rule are adaptations;
no regret theorem for this extension is claimed.
The count \(a\) is determined without reward-based tuning. 
For repeated fixed
features, aggregating pseudo-rewards as
\(\operatorname{Binomial}(aN_i,1/2)\) is exact; changing-context runs
resample perturbations for the full history.

\paragraph{\QGLOC.}
We use the identity link for the linear model, so
\(L_\mu=\kappa=1\) in \citet{jun2017scalable}, distinct from the feature bound \(L\).
Set \(\epsilon=\lambda=1\), \(\delta_{\mathrm G}=\delta/2\), and the
Theorem~5 choice \(c_0=((L_\mu+R)/\kappa)^{-1/2}=1/\sqrt2\).
The ONS predictions, not the rewards, define its center. With
\(w_1=0\), \(A_0=\epsilon I_d\), and metric projection \(\Pi^{A_s}\)
onto \(\{w:\|w\|_2\le S\}\), compute
\begin{align*}
    A_s&=A_{s-1}+x_sx_s^\top,&
    h_s&=x_s^\top w_s,& g_s&=h_s-y_s,\\
    w_{s+1}&=\Pi^{A_s}(w_s-g_sA_s^{-1}x_s),&
    B_n&=2\epsilon S^2+\frac12\sum_{s\le n}g_s^2x_s^\top A_s^{-1}x_s.
\end{align*}
Define \(v_n=\sum_{s\le n}x_sh_s\),
\(\widehat\theta_t^{\mathrm G}=V_t^{-1}v_{t-1}\), and
\begin{align*}
    H_{\mathrm G}(B)
      &=1+4B+8R^2\log\!\left[
          \frac{2}{\delta_{\mathrm G}}
          \sqrt{1+2B+\frac{4R^4}{\delta_{\mathrm G}^2}}\right],\\
    q_n^{\mathrm{raw}}
      &=H_{\mathrm G}(B_n)+\lambda S^2
          -\left(\sum_{s\le n}h_s^2-v_n^\top V_{n+1}^{-1}v_n\right),\\
    q_0&=\lambda S^2,\qquad q_n=\max\{q_{n-1},q_n^{\mathrm{raw}}\}.
\end{align*}
Thus \(q_n\) is a nondecreasing \emph{squared} confidence radius.
Using the source's norm-based definition,
\[
    m_t=\frac{r_{\min}}{\sqrt{\lambda_{\max}(V_t)}},\qquad
    b_t^{\mathrm G}(x)=\frac{q_{t-1}^{1/4}}{4c_0m_t}\,z_t(x),
\]
select the maximizer of
\(x^\top\widehat\theta_t^{\mathrm G}+b_t^{\mathrm G}(x)\).
Projection and eigenvalues are computed numerically; no approximate hashing
or empirical bonus multiplier is used.

\paragraph{\UCBL.}
We use Algorithm~2 and Theorem~7, equation~(15), in the revised version of
\citet{simchi2023regret}, specifically their up-to-date revision in October 2025.
For pre-action variance \(z\), its anytime family is
\[
    \operatorname{rad}_t(z)
       =\min\!\left\{\eta(t/d)^\alpha\sqrt d\,z,
                       \sqrt{f(t)z}\right\}+\sqrt{dz}.
\]
We fix \(\alpha=1/2\), \(\eta=R\), and
\(f(t)=R^2d[\log(et)]^2\). This nondecreasing \(f\) satisfies
\(f(t)=\omega(\log t)\) for fixed \(d,R>0\), as required by that family.
It is our fixed admissible choice, not a unique function prescribed by the
authors. The implemented bonus is exactly
\begin{equation}
    b_t^{\mathrm{UCB\text{-}L}}(x)
       =\min\!\left\{R\sqrt t\,z_t(x),
                       R\sqrt{d\,z_t(x)}\log(et)\right\}
           +\sqrt{d\,z_t(x)}.
    \label{eq:experiment-ucbl-bonus}
\end{equation}
The action maximizes this bonus plus \(x^\top\widehat\theta_t\).
In particular, the additive linear term is retained, and the cap contains
\(\log(et)\), not \(\sqrt{\log T}\).

\paragraph{\EQOL.}
We use the exact gap-agnostic schedule of
Corollary~\ref{cor:EQOL-gap-independent}, with
\[
    \mathsf D_t=d\left(1+\frac{L^2}{\lambda}\right)
                \log\!\left(1+\frac{tL^2}{\lambda d}\right),
    \qquad
    \overline\beta_t(\delta)=\sqrt\lambda S+
       R\sqrt{d\log\!\left(1+\frac{tL^2}{\lambda d}\right)
                         +2\log(1/\delta)},
\]
\[
    c_{1,t}=\frac{\overline\beta_t(\delta)}2\sqrt{\frac{t}{\mathsf D_t}},
    \qquad c_{2,t}=\overline\beta_t(\delta),\qquad
    b_t^{\mathrm{EQOL}}(x)
       =\min\{c_{1,t}z_t(x),c_{2,t}\sqrt{z_t(x)}\}.
\]
The action maximizes \(x^\top\widehat\theta_t+b_t^{\mathrm{EQOL}}(x)\).
The same rule is used in every configuration and benchmark, without
empirical multipliers or knowledge of reward gaps.

\paragraph{Implementation.}
Experimental runs use Python~3.12.14 and NumPy~2.3.5, with four worker processes and
single-threaded numerical-library settings.
Full regret trajectories, actions, selected bonuses, coefficient diagnostics,
and seeds are retained for every replication.

\subsection{Additional experiment with an oblivious adversary}
\label{app:additional experiment}

\paragraph{Time-varying Gaussian features.}
We use \(K\in\{20,40,80,160\}\), \(d\in\{20,30,40,50\}\),
\(T=1000\), and \(20\) replications per configuration.
Sample \(\theta_*\) uniformly from the unit sphere and complete it to an
orthonormal basis \([\theta_*,U_\perp]\).
The completion uses a fixed Gaussian seed \(12345\) followed by QR
orthogonalization. Partition the columns of \(U_\perp\) into \(M=8\)
consecutive blocks \(U_1,\ldots,U_M\), with block sizes differing by at most one.
The active block is
\[
    p(t)=1+\left(\left\lfloor\frac{t-1}{100}\right\rfloor\bmod 8\right).
\]
Before any algorithm acts, independently generate all raw arms according to
\[
    \widetilde x_{t,i}
       =z_{t,i}^{(0)}\theta_*
        +2.2\,U_{p(t)}z_{t,i}^{(p)}
        +0.2\,U_\perp z_{t,i}^{(\perp)},
\]
where \(z_{t,i}^{(0)}\sim\Ncal(0.15,1.2^2)\), and the other two vectors
are independent standard Gaussians of the corresponding dimensions.
The background component spans the entire orthogonal complement,
including the active block. Apply the common norm cap
\[
    x_{t,i}=\widetilde x_{t,i}
             \min\!\left\{1,\frac{4}{\|\widetilde x_{t,i}\|_2}\right\}.
\]
Rewards are \(y_t=x_t^\top\theta_*+\eta_t\), with
\(\eta_t\overset{\mathrm{i.i.d.}}\sim\Ncal(0,1)\).
All six methods use exactly the coefficient rules above, with \(L=4\).
\QGLOC receives the feature-only bound
\(r_{\min}=\min_{t,i}\|x_{t,i}\|_2\), computed from the pregenerated sequence;
this scalar bound is supplied in advance, while action sets are revealed
round by round and future rewards are not revealed.

This is an oblivious construction: the entire context sequence is fixed
before interaction and does not respond to any method's actions or rewards.
It does depend on the sampled \(\theta_*\), through the decomposition into
signal and orthogonal directions. Thus it is a structured stress test of
changing nuisance-direction variance, not an assumption-free model of
arbitrary real-world contexts or a claim of worst-case empirical coverage.

\begin{figure}[t]
    \centering
    \includegraphics[width=\textwidth]{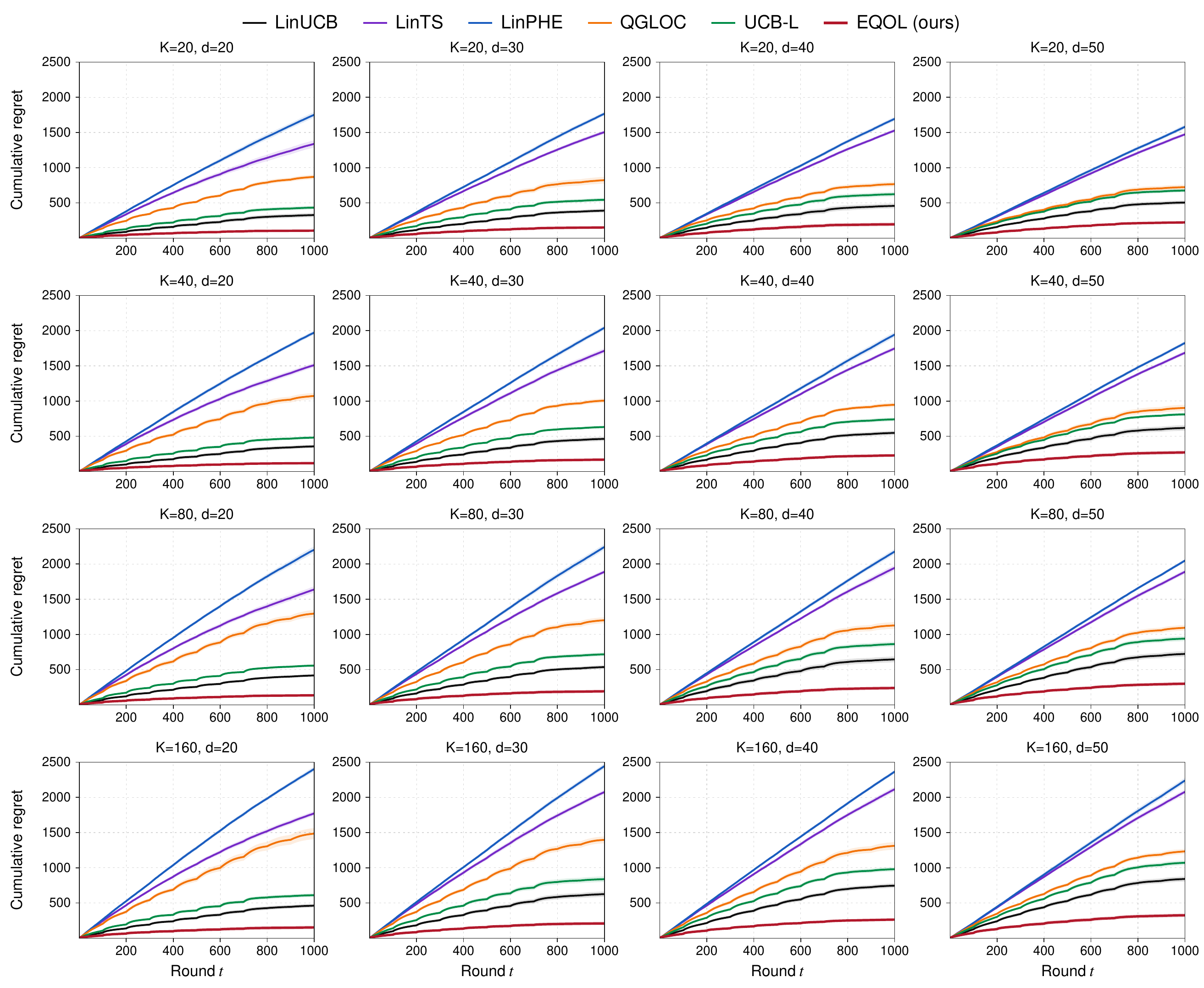}
    \vspace{-0.3cm}
    \caption{Oblivious time-varying Gaussian features over \(T=1000\) rounds.
    All six methods use the same fixed coefficient rules as in the main
    experiments. Curves show mean cumulative pseudo-regret over \(20\)
    replications; shading is one sample standard deviation.}
    \label{fig:oblivious_gaussian_experiment}
\end{figure}

\paragraph{Results.}
\EQOL has the lowest mean  regret in all \(16\) configurations in
Figure~\ref{fig:oblivious_gaussian_experiment}.
Its final mean regret ranges from approximately \(106\) to \(326\).
The closest baseline is \LinUCB in every configuration.
The final mean-regret difference from that baseline is at least \(221\),
and averages approximately \(337\) across configurations.
Equivalently, the per-configuration reduction is \(55.8\%\)--\(67.6\%\).
These results show that the observed advantage is not restricted to fixed
arms, while remaining specific to this declared, previously developed
context-generation process and the evaluated coefficient rules.

\begin{figure}[t]
    \centering
    \includegraphics[width=\textwidth]{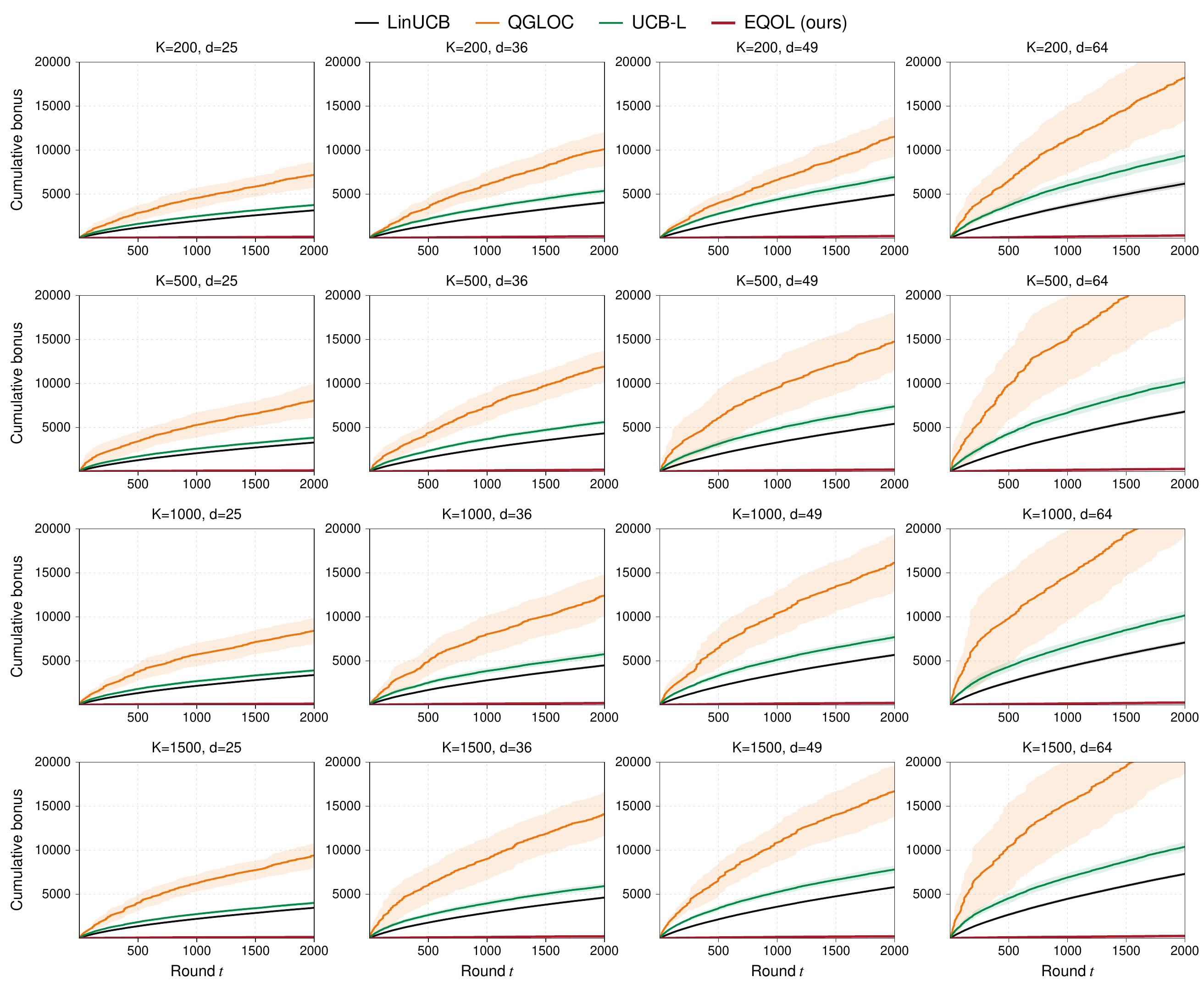}
    \vspace{-0.3cm}
    \caption{Cumulative selected bonuses on MovieLens over \(T=2000\)
    rounds, in algorithm-update reward units. Curves and shading show the
    mean and one sample standard deviation over \(20\) replications.
    Each method is evaluated along its own trajectory.
    Values above \(20{,}000\) are outside the displayed range; the underlying
    trajectories are not truncated.}
    \label{fig:movielens_bonus}
\end{figure}

\subsection{Exploration-bonus comparison}
\label{app:bonus-comparison}

We measure the selected exploration bonuses of \LinUCB, \QGLOC, \UCBL,
and \EQOL in the same MovieLens configurations as
Figure~\ref{fig:movielens_experiment}, with \(T=2000\) and \(20\) replications.
\LinTS and \LinPHE randomize their estimates and do not use an explicit
nonnegative scalar index bonus; we do not assign them an artificial one.
For each included method \(A\), record its bonus before the update and form
\[
    C_A(t)=\sum_{s=1}^{t}b_s^A(x_s^A).
\]
The matrices, estimates, and selected actions in this definition belong to
method \(A\)'s own history. Using the notation above, the four bonuses are
\begin{align*}
    b_t^{\mathrm{UCB}}(x)
       &=\beta_t^{\mathrm{UCB}}\sqrt{z_t(x)},\\
    b_t^{\mathrm G}(x)
       &=\frac{q_{t-1}^{1/4}}{4c_0m_t}\,z_t(x),\\
    b_t^{\mathrm{UCB\text{-}L}}(x)
       &=\min\!\left\{R\sqrt t\,z_t(x),
                       R\sqrt{d\,z_t(x)}\log(et)\right\}
           +\sqrt{d\,z_t(x)},\\
    b_t^{\mathrm{EQOL}}(x)
       &=\min\!\left\{c_{1,t}z_t(x),c_{2,t}\sqrt{z_t(x)}\right\}.
\end{align*}

Both \UCBL and \EQOL contain a capped quadratic component, but \UCBL
retains an additional linear term. \QGLOC uses a quadratic bonus with its
own ONS-based confidence conversion and norm-dependent coefficient.
These distinctions matter in addition to the quadratic-versus-linear
dependence on uncertainty.

Bonuses are reported in algorithm-update reward units, without the factor
of \(4\) used to convert MovieLens regret to the rating scale.
For each replication we first accumulate the bonuses, then compute the
mean and sample standard deviation across replications.
The bonus runs reproduce the actions and regrets of the corresponding
MovieLens regret runs exactly.

\paragraph{Discussion.}
Averaging the final mean cumulative bonuses equally across the \(16\)
configurations gives approximately \(4996\) for \LinUCB, \(14{,}382\) for
\QGLOC, \(6752\) for \UCBL, and \(205\) for \EQOL.
The smaller \EQOL bonuses accompany lower regret in these runs and are
consistent with reduced exploration incentives in well-measured directions.
They are not themselves a regret measure or proof of a causal explanation:
the methods have different histories, and \QGLOC also uses a different
estimator. The linear cap limits the quadratic bonus for uncertain actions;
it is not an additional lower bound on exploration.
It is important to note that the theoretical guarantees for \EQOL follow from controlling both the
exploration cost and the quasi-optimistic residual, not simply from smaller bonuses~alone.


\clearpage
\section*{NeurIPS Paper Checklist}

\begin{enumerate}

\item {\bf Claims}
    \item[] Question: Do the main claims made in the abstract and introduction accurately reflect the paper's contributions and scope?
    \item[] Answer: \answerYes{}{} 
    \item[] Justification: The main claims made in the abstract and introduction accurately reflect the paper's contribution and scope.
    \item[] Guidelines:
    \begin{itemize}
        \item The answer \answerNA{} means that the abstract and introduction do not include the claims made in the paper.
        \item The abstract and/or introduction should clearly state the claims made, including the contributions made in the paper and important assumptions and limitations. A \answerNo{} or \answerNA{} answer to this question will not be perceived well by the reviewers. 
        \item The claims made should match theoretical and experimental results, and reflect how much the results can be expected to generalize to other settings. 
        \item It is fine to include aspirational goals as motivation as long as it is clear that these goals are not attained by the paper. 
    \end{itemize}

\item {\bf Limitations}
    \item[] Question: Does the paper discuss the limitations of the work performed by the authors?
    \item[] Answer: \answerYes{} 
    \item[] Justification: Limitations of the experimental evaluation are discussed in Section~5 and Appendix~D.1. The limitation of linearity is mentioned in Section~6.
    \item[] Guidelines:
    \begin{itemize}
        \item The answer \answerNA{} means that the paper has no limitation while the answer \answerNo{} means that the paper has limitations, but those are not discussed in the paper. 
        \item The authors are encouraged to create a separate ``Limitations'' section in their paper.
        \item The paper should point out any strong assumptions and how robust the results are to violations of these assumptions (e.g., independence assumptions, noiseless settings, model well-specification, asymptotic approximations only holding locally). The authors should reflect on how these assumptions might be violated in practice and what the implications would be.
        \item The authors should reflect on the scope of the claims made, e.g., if the approach was only tested on a few datasets or with a few runs. In general, empirical results often depend on implicit assumptions, which should be articulated.
        \item The authors should reflect on the factors that influence the performance of the approach. For example, a facial recognition algorithm may perform poorly when image resolution is low or images are taken in low lighting. Or a speech-to-text system might not be used reliably to provide closed captions for online lectures because it fails to handle technical jargon.
        \item The authors should discuss the computational efficiency of the proposed algorithms and how they scale with dataset size.
        \item If applicable, the authors should discuss possible limitations of their approach to address problems of privacy and fairness.
        \item While the authors might fear that complete honesty about limitations might be used by reviewers as grounds for rejection, a worse outcome might be that reviewers discover limitations that aren't acknowledged in the paper. The authors should use their best judgment and recognize that individual actions in favor of transparency play an important role in developing norms that preserve the integrity of the community. Reviewers will be specifically instructed to not penalize honesty concerning limitations.
    \end{itemize}

\item {\bf Theory assumptions and proofs}
    \item[] Question: For each theoretical result, does the paper provide the full set of assumptions and a complete (and correct) proof?
    \item[] Answer: \answerYes{} 
    \item[] Justification: The full set of assumptions is provided in \pref{sec:preliminaries} and the complete proof is provided in \pref{app:proof}.
    \item[] Guidelines:
    \begin{itemize}
        \item The answer \answerNA{} means that the paper does not include theoretical results. 
        \item All the theorems, formulas, and proofs in the paper should be numbered and cross-referenced.
        \item All assumptions should be clearly stated or referenced in the statement of any theorems.
        \item The proofs can either appear in the main paper or the supplemental material, but if they appear in the supplemental material, the authors are encouraged to provide a short proof sketch to provide intuition. 
        \item Inversely, any informal proof provided in the core of the paper should be complemented by formal proofs provided in appendix or supplemental material.
        \item Theorems and Lemmas that the proof relies upon should be properly referenced. 
    \end{itemize}

    \item {\bf Experimental result reproducibility}
    \item[] Question: Does the paper fully disclose all the information needed to reproduce the main experimental results of the paper to the extent that it affects the main claims and/or conclusions of the paper (regardless of whether the code and data are provided or not)?
    \item[] Answer: \answerYes{} 
    \item[] Justification: 
    The experimental descriptions in  \pref{sec:experiment}, and \pref{app:experiment-details},
    together with the provided code, are sufficient to reproduce
    the main experimental results.
    \item[] Guidelines:
    \begin{itemize}
        \item The answer \answerNA{} means that the paper does not include experiments.
        \item If the paper includes experiments, a \answerNo{} answer to this question will not be perceived well by the reviewers: Making the paper reproducible is important, regardless of whether the code and data are provided or not.
        \item If the contribution is a dataset and\slash or model, the authors should describe the steps taken to make their results reproducible or verifiable. 
        \item Depending on the contribution, reproducibility can be accomplished in various ways. For example, if the contribution is a novel architecture, describing the architecture fully might suffice, or if the contribution is a specific model and empirical evaluation, it may be necessary to either make it possible for others to replicate the model with the same dataset, or provide access to the model. In general. releasing code and data is often one good way to accomplish this, but reproducibility can also be provided via detailed instructions for how to replicate the results, access to a hosted model (e.g., in the case of a large language model), releasing of a model checkpoint, or other means that are appropriate to the research performed.
        \item While NeurIPS does not require releasing code, the conference does require all submissions to provide some reasonable avenue for reproducibility, which may depend on the nature of the contribution. For example
        \begin{enumerate}
            \item If the contribution is primarily a new algorithm, the paper should make it clear how to reproduce that algorithm.
            \item If the contribution is primarily a new model architecture, the paper should describe the architecture clearly and fully.
            \item If the contribution is a new model (e.g., a large language model), then there should either be a way to access this model for reproducing the results or a way to reproduce the model (e.g., with an open-source dataset or instructions for how to construct the dataset).
            \item We recognize that reproducibility may be tricky in some cases, in which case authors are welcome to describe the particular way they provide for reproducibility. In the case of closed-source models, it may be that access to the model is limited in some way (e.g., to registered users), but it should be possible for other researchers to have some path to reproducing or verifying the results.
        \end{enumerate}
    \end{itemize}

\pagebreak
\item {\bf Open access to data and code}
    \item[] Question: Does the paper provide open access to the data and code, with sufficient instructions to faithfully reproduce the main experimental results, as described in supplemental material?
    \item[] Answer: \answerYes{} 
    \item[] Justification: The code that can be immediately run is provided as supplemental material.
    \item[] Guidelines:
    \begin{itemize}
        \item The answer \answerNA{} means that paper does not include experiments requiring code.
        \item Please see the NeurIPS code and data submission guidelines (\url{https://neurips.cc/public/guides/CodeSubmissionPolicy}) for more details.
        \item While we encourage the release of code and data, we understand that this might not be possible, so \answerNo{} is an acceptable answer. Papers cannot be rejected simply for not including code, unless this is central to the contribution (e.g., for a new open-source benchmark).
        \item The instructions should contain the exact command and environment needed to run to reproduce the results. See the NeurIPS code and data submission guidelines (\url{https://neurips.cc/public/guides/CodeSubmissionPolicy}) for more details.
        \item The authors should provide instructions on data access and preparation, including how to access the raw data, preprocessed data, intermediate data, and generated data, etc.
        \item The authors should provide scripts to reproduce all experimental results for the new proposed method and baselines. If only a subset of experiments are reproducible, they should state which ones are omitted from the script and why.
        \item At submission time, to preserve anonymity, the authors should release anonymized versions (if applicable).
        \item Providing as much information as possible in supplemental material (appended to the paper) is recommended, but including URLs to data and code is permitted.
    \end{itemize}

\item {\bf Experimental setting/details}
    \item[] Question: Does the paper specify all the training and test details (e.g., data splits, hyperparameters, how they were chosen, type of optimizer) necessary to understand the results?
    \item[] Answer: \answerYes{} 
    \item[] Justification: The experiment setting is described in \pref{sec:experiment} and \pref{app:experiment}, and the full code is provided as supplemental material.
    \item[] Guidelines:
    \begin{itemize}
        \item The answer \answerNA{} means that the paper does not include experiments.
        \item The experimental setting should be presented in the core of the paper to a level of detail that is necessary to appreciate the results and make sense of them.
        \item The full details can be provided either with the code, in appendix, or as supplemental material.
    \end{itemize}

\item {\bf Experiment statistical significance}
    \item[] Question: Does the paper report error bars suitably and correctly defined or other appropriate information about the statistical significance of the experiments?
    \item[] Answer: \answerYes{} 
    \item[] Justification: The experiment results include 1-sigma error bars as mentioned in \pref{app:experiment}.
    \item[] Guidelines:
    \begin{itemize}
        \item The answer \answerNA{} means that the paper does not include experiments.
        \item The authors should answer \answerYes{} if the results are accompanied by error bars, confidence intervals, or statistical significance tests, at least for the experiments that support the main claims of the paper.
        \item The factors of variability that the error bars are capturing should be clearly stated (for example, train/test split, initialization, random drawing of some parameter, or overall run with given experimental conditions).
        \item The method for calculating the error bars should be explained (closed form formula, call to a library function, bootstrap, etc.)
        \item The assumptions made should be given (e.g., Normally distributed errors).
        \item It should be clear whether the error bar is the standard deviation or the standard error of the mean.
        \item It is OK to report 1-sigma error bars, but one should state it. The authors should preferably report a 2-sigma error bar than state that they have a 96\% CI, if the hypothesis of Normality of errors is not verified.
        \item For asymmetric distributions, the authors should be careful not to show in tables or figures symmetric error bars that would yield results that are out of range (e.g., negative error rates).
        \item If error bars are reported in tables or plots, the authors should explain in the text how they were calculated and reference the corresponding figures or tables in the text.
    \end{itemize}

\item {\bf Experiments compute resources}
    \item[] Question: For each experiment, does the paper provide sufficient information on the computer resources (type of compute workers, memory, time of execution) needed to reproduce the experiments?
    \item[] Answer: \answerYes{} 
    \item[] Justification: Compute resources are described at the end of \pref{app:experiment-details}.
    \item[] Guidelines:
    \begin{itemize}
        \item The answer \answerNA{} means that the paper does not include experiments.
        \item The paper should indicate the type of compute workers CPU or GPU, internal cluster, or cloud provider, including relevant memory and storage.
        \item The paper should provide the amount of compute required for each of the individual experimental runs as well as estimate the total compute. 
        \item The paper should disclose whether the full research project required more compute than the experiments reported in the paper (e.g., preliminary or failed experiments that didn't make it into the paper). 
    \end{itemize}
    
\item {\bf Code of ethics}
    \item[] Question: Does the research conducted in the paper conform, in every respect, with the NeurIPS Code of Ethics \url{https://neurips.cc/public/EthicsGuidelines}?
    \item[] Answer: \answerYes{}{} 
    \item[] Justification: The research in the paper conforms, in every respect, with the NeurIPS Code of Ethics.
    \item[] Guidelines:
    \begin{itemize}
        \item The answer \answerNA{} means that the authors have not reviewed the NeurIPS Code of Ethics.
        \item If the authors answer \answerNo, they should explain the special circumstances that require a deviation from the Code of Ethics.
        \item The authors should make sure to preserve anonymity (e.g., if there is a special consideration due to laws or regulations in their jurisdiction).
    \end{itemize}

\item {\bf Broader impacts}
    \item[] Question: Does the paper discuss both potential positive societal impacts and negative societal impacts of the work performed?
    \item[] Answer: \answerNA{} 
    \item[] Justification: There is no societal impact of the work performed.
    \item[] Guidelines:
    \begin{itemize}
        \item The answer \answerNA{} means that there is no societal impact of the work performed.
        \item If the authors answer \answerNA{} or \answerNo, they should explain why their work has no societal impact or why the paper does not address societal impact.
        \item Examples of negative societal impacts include potential malicious or unintended uses (e.g., disinformation, generating fake profiles, surveillance), fairness considerations (e.g., deployment of technologies that could make decisions that unfairly impact specific groups), privacy considerations, and security considerations.
        \item The conference expects that many papers will be foundational research and not tied to particular applications, let alone deployments. However, if there is a direct path to any negative applications, the authors should point it out. For example, it is legitimate to point out that an improvement in the quality of generative models could be used to generate Deepfakes for disinformation. On the other hand, it is not needed to point out that a generic algorithm for optimizing neural networks could enable people to train models that generate Deepfakes faster.
        \item The authors should consider possible harms that could arise when the technology is being used as intended and functioning correctly, harms that could arise when the technology is being used as intended but gives incorrect results, and harms following from (intentional or unintentional) misuse of the technology.
        \item If there are negative societal impacts, the authors could also discuss possible mitigation strategies (e.g., gated release of models, providing defenses in addition to attacks, mechanisms for monitoring misuse, mechanisms to monitor how a system learns from feedback over time, improving the efficiency and accessibility of ML).
    \end{itemize}
    
\item {\bf Safeguards}
    \item[] Question: Does the paper describe safeguards that have been put in place for responsible release of data or models that have a high risk for misuse (e.g., pre-trained language models, image generators, or scraped datasets)?
    \item[] Answer: \answerNA{} 
    \item[] Justification: This paper poses no such risks.
    \item[] Guidelines:
    \begin{itemize}
        \item The answer \answerNA{} means that the paper poses no such risks.
        \item Released models that have a high risk for misuse or dual-use should be released with necessary safeguards to allow for controlled use of the model, for example by requiring that users adhere to usage guidelines or restrictions to access the model or implementing safety filters. 
        \item Datasets that have been scraped from the Internet could pose safety risks. The authors should describe how they avoided releasing unsafe images.
        \item We recognize that providing effective safeguards is challenging, and many papers do not require this, but we encourage authors to take this into account and make a best faith effort.
    \end{itemize}

\item {\bf Licenses for existing assets}
    \item[] Question: Are the creators or original owners of assets (e.g., code, data, models), used in the paper, properly credited and are the license and terms of use explicitly mentioned and properly respected?
\item[] Answer: \answerYes{}
\item[] Justification: We use the MovieLens 100K dataset provided by
GroupLens Research and credit its creators~\citep{harper2015movielens}.
The dataset is used for noncommercial research under the GroupLens
usage license, whose terms are available in the official
README\footnote{\url{https://files.grouplens.org/datasets/movielens/ml-100k/README}}.
    \item[] Guidelines:
    \begin{itemize}
        \item The answer \answerNA{} means that the paper does not use existing assets.
        \item The authors should cite the original paper that produced the code package or dataset.
        \item The authors should state which version of the asset is used and, if possible, include a URL.
        \item The name of the license (e.g., CC-BY 4.0) should be included for each asset.
        \item For scraped data from a particular source (e.g., website), the copyright and terms of service of that source should be provided.
        \item If assets are released, the license, copyright information, and terms of use in the package should be provided. For popular datasets, \url{paperswithcode.com/datasets} has curated licenses for some datasets. Their licensing guide can help determine the license of a dataset.
        \item For existing datasets that are re-packaged, both the original license and the license of the derived asset (if it has changed) should be provided.
        \item If this information is not available online, the authors are encouraged to reach out to the asset's creators.
    \end{itemize}

\item {\bf New assets}
    \item[] Question: Are new assets introduced in the paper well documented and is the documentation provided alongside the assets?
    \item[] Answer: \answerNA{} 
    \item[] Justification: This paper does not release new assets.
    \item[] Guidelines:
    \begin{itemize}
        \item The answer \answerNA{} means that the paper does not release new assets.
        \item Researchers should communicate the details of the dataset\slash code\slash model as part of their submissions via structured templates. This includes details about training, license, limitations, etc. 
        \item The paper should discuss whether and how consent was obtained from people whose asset is used.
        \item At submission time, remember to anonymize your assets (if applicable). You can either create an anonymized URL or include an anonymized zip file.
    \end{itemize}

\item {\bf Crowdsourcing and research with human subjects}
    \item[] Question: For crowdsourcing experiments and research with human subjects, does the paper include the full text of instructions given to participants and screenshots, if applicable, as well as details about compensation (if any)? 
    \item[] Answer: \answerNA{} 
    \item[] Justification: This paper does not involve crowdsourcing nor research with human subjects.
    \item[] Guidelines:
    \begin{itemize}
        \item The answer \answerNA{} means that the paper does not involve crowdsourcing nor research with human subjects.
        \item Including this information in the supplemental material is fine, but if the main contribution of the paper involves human subjects, then as much detail as possible should be included in the main paper. 
        \item According to the NeurIPS Code of Ethics, workers involved in data collection, curation, or other labor should be paid at least the minimum wage in the country of the data collector. 
    \end{itemize}

\item {\bf Institutional review board (IRB) approvals or equivalent for research with human subjects}
    \item[] Question: Does the paper describe potential risks incurred by study participants, whether such risks were disclosed to the subjects, and whether Institutional Review Board (IRB) approvals (or an equivalent approval/review based on the requirements of your country or institution) were obtained?
    \item[] Answer: \answerNA{} 
    \item[] Justification: This paper does not involve crowdsourcing nor research with human subjects.
    \item[] Guidelines:
    \begin{itemize}
        \item The answer \answerNA{} means that the paper does not involve crowdsourcing nor research with human subjects.
        \item Depending on the country in which research is conducted, IRB approval (or equivalent) may be required for any human subjects research. If you obtained IRB approval, you should clearly state this in the paper. 
        \item We recognize that the procedures for this may vary significantly between institutions and locations, and we expect authors to adhere to the NeurIPS Code of Ethics and the guidelines for their institution. 
        \item For initial submissions, do not include any information that would break anonymity (if applicable), such as the institution conducting the review.
    \end{itemize}

\item {\bf Declaration of LLM usage}
    \item[] Question: Does the paper describe the usage of LLMs if it is an important, original, or non-standard component of the core methods in this research? Note that if the LLM is used only for writing, editing, or formatting purposes and does \emph{not} impact the core methodology, scientific rigor, or originality of the research, declaration is not required.
    \item[] Answer: \answerNA{} 
    \item[] Justification: The core method development in this research does not involve LLMs as any important, original, or non-standard components.
    \item[] Guidelines:
    \begin{itemize}
        \item The answer \answerNA{} means that the core method development in this research does not involve LLMs as any important, original, or non-standard components.
        \item Please refer to our LLM policy in the NeurIPS handbook for what should or should not be described.
    \end{itemize}

\end{enumerate}

\end{document}